\documentclass[10pt]{article} 
\usepackage[accepted]{tmlr}

\usepackage{amsmath,amsfonts,bm}

\def\eqref#1{equation~\ref{#1}}

\def\1{\bm{1}}

\DeclareMathAlphabet{\mathsfit}{\encodingdefault}{\sfdefault}{m}{sl}
\SetMathAlphabet{\mathsfit}{bold}{\encodingdefault}{\sfdefault}{bx}{n}

\usepackage{hyperref}
\usepackage{xcolor}
\definecolor{mydarkblue}{rgb}{0,0.08,0.45}
\hypersetup{colorlinks=true, linkcolor=mydarkblue, citecolor=mydarkblue, urlcolor=mydarkblue}
\usepackage{url}
\usepackage{graphicx}
\usepackage{enumitem}
\usepackage{booktabs}
\usepackage{multirow}
\usepackage{diagbox}
\usepackage{makecell}
\usepackage{float}

\usepackage{algorithm}
\usepackage{algpseudocode}
\newcommand{\std}[1]{\scriptsize{$\pm$#1}}
\newcommand{\ms}[2]{#1\std{#2}} 

\title{From Quantity to Quality: Cross-Domain Spatial-Temporal Imputation for Water Quality Data with Missing Values}

\author{\name Kexin Zhang$^{*}$ \email kzhang70@usc.edu \\
      \addr University of Southern California
      \AND
      \name Ruiyao Xu \email ruiyaoxu2028@u.northwestern.edu \\
      \addr Northwestern University
      \AND
      \name Noah Rudko \email nrudko@uark.edu \\
      \addr University of Arkansas
      \AND
      \name Ting Liu \email tingl@uark.edu \\
      \addr University of Arkansas
      \AND
      \name Chen Ma \email chenma@cityu.edu.hk \\
      \addr City University of Hong Kong
      \AND
      \name Rebecca L. Muenich \email rlogsdo@uark.edu \\
      \addr University of Arkansas
      \AND
      \name K. Selcuk Candan \email candan@asu.edu \\
      \addr Arizona State University
      \AND
      \name Kaize Ding$^{\dagger}$ \email kaize.ding@northwestern.edu \\
      \addr Northwestern University}

\def\month{12}  
\def\year{2026} 
\def\openreview{\url{https://openreview.net/forum?id=JjAZ7LjMcd}} 

\begin{document}

\maketitle
{\renewcommand{\thefootnote}{}\footnotetext{$^{*}$Work done during an internship at Northwestern University. \quad $^{\dagger}$Corresponding author.}}

\begin{abstract}

Hydrological systems routinely monitor both water quantity data (e.g., daily discharge) and water quality data (e.g., nutrient concentrations) at the same set of stations. These indicators share a common spatial topology but differ in temporal dynamics and data completeness: quantity data are densely recorded, whereas quality data are sparse due to measurement difficulties or costs. This raises a key research problem: imputing sparsely observed \textit{water quality} indicators (i.e., target domain) by transferring knowledge from abundant \textit{water quantity} indicators (i.e., source domain). Existing spatial-temporal imputation methods are typically trained independently for each indicator, failing to explicitly leverage the shared spatial topology or adapt to target-specific temporal dynamics. We propose a cross-domain diffusion model for spatial-temporal imputation. It integrates a shared spatial graph neural network to capture spatially invariant dependencies across domains, together with domain-specific temporal transformers that model distinct temporal patterns. Knowledge transfer is further enhanced by dual-level alignment: (i) spatial structural alignment that encourages similarity between the correlation matrices of spatial nodes across domains, and (ii) frequency-domain temporal alignment that transfers shared low-frequency trends to mitigate distribution discrepancy. Experiments on three water quality indicators from one hydrological monitoring network, under both point-wise and block-wise missingness, show that our method achieves the best accuracy in most settings, with the clearest gains under block-wise missingness. Code implementation is available here\footnote{\url{https://github.com/kexin-kxzhang/CAPRI}}.
\end{abstract}
\section{Introduction}
\label{sec:intro}


Monitoring networks in rivers and streams routinely collect environmental indicators~\footnote{In hydrology, measurements of each indicator collected from multiple stations form a multivariate time series.} to support water resource management and ecological assessment~\citep{sun2022graph}.
However, many water quality indicators, such as nutrient concentrations, suffer from severe missingness because they require costly laboratory analysis and infrequent manual sampling~\citep{hammoumi2024seasonal}.
The resulting missing records limit downstream tasks such as forecasting and anomaly detection~\citep{yang2025revisiting, yang2026observations, wang2026timebraid, hulandscape}, making reliable imputation of water quality data essential~\citep{zhu2026mustang}.

\begin{figure}[t]
\centering
\includegraphics[width=0.73\linewidth]{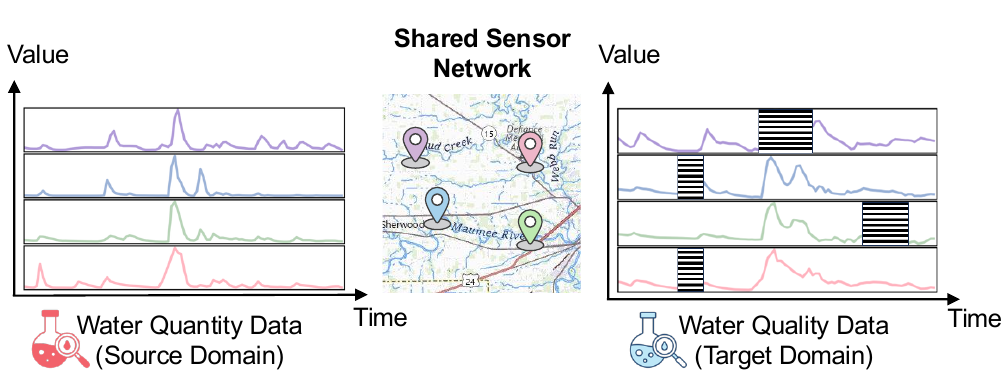} 
\vskip -1em
\caption{Example of two indicators collected at the same stations. Water quality is heavily missing, while water quantity is densely and continuously recorded. Stripes indicate missing observations.}
\label{fig:illustration}
\end{figure}

Traditional statistical and machine learning imputation methods, such as mean-filling, interpolation, and matrix factorization, are computationally efficient but struggle with complex temporal dynamics~\citep{wang2024deep}. 
Deep learning methods based on recurrent neural networks (RNNs)~\citep{cao2018brits, che2018recurrent}, variational autoencoders (VAEs), and Generative Adversarial Networks (GANs)~\citep{luo2018multivariate, fortuin2020gp, miao2021generative} improve imputation performance by modeling nonlinear temporal dependencies.
Recently, diffusion probabilistic models (DPMs)~\citep{tashiro2021csdi, zhou2024mtsci, yang2024frequency} have shown strong performance by progressively denoising corrupted inputs.
To further enhance spatial modeling, methods like PriSTI~\citep{liu2023pristi} and RDPI~\citep{liu2025rdpi} incorporate graph neural networks (GNNs) into DPMs.
Despite these advances, most existing methods rely solely on the sparse observations of the indicators of interest when imputing water quality.
In practice, however, hydrological monitoring networks also record \textit{water quantity} indicators (e.g., daily flow 
measuring the amount of water) continuously and at low cost, resulting in much denser and more complete data than \textit{water quality} indicators, as illustrated in Fig.~\ref{fig:illustration}.
This raises the question: \emph{can knowledge from well-observed quantity data (source domain) improve the imputation of sparsely observed quality data (target domain)?}

Despite the potential to leverage source domain data, imputing water quality indicators remains particularly challenging due to two interconnected factors. First, water quantity and quality indicators arise from different physical and biogeochemical processes and therefore exhibit distinct temporal dynamics~\citep{chiu2024universal, ma2024wave}. Quantity data often evolve smoothly, while quality data may present irregular fluctuations, delayed responses, or abrupt spikes caused by rainfall event or biological activity.
Such discrepancies make temporal patterns from the source domain difficult to directly adapt to the target domain.
Second, severe missingness of water quality indicators further complicates the problem~\citep{kim2025battling, ragab2023adatime}.
Sparse observations weaken the training signal, complicating 
the reliable estimation of temporal dependencies and underlying dynamics.
When large portions of the series are missing, even advanced imputation models struggle to recover stable trends or recurring cycles~\citep{liu2023pristi, yang2026glocal}.

Importantly, hydrological monitoring networks provide a shared spatial structure that can help mitigate these difficulties.
Both water quantity and quality indicators are collected at the same sensor stations, forming a common graph where nodes represent stations and edges encode hydrological connectivity along the river network, which naturally serves as a bridge for \emph{cross-domain knowledge transfer}.
In this way, spatial aggregation allows each station to incorporate information from neighbors, effectively compensating for local missingness and alleviating data sparsity.
In addition, the spatial dependencies between stations are largely invariant across domains~\citep{wang2023sensor}, as station correlations are governed by the same river network.
As a result, the spatial dependencies learned from densely observed source domain can provide transferable structural knowledge to support the sparsely observed target domain.

In this paper, we propose \textsc{Capri} (\underline{C}ross-Dom\underline{a}in S\underline{p}atal-tempo\underline{r}al \underline{I}mputation), 
a novel conditional diffusion-based framework that imputes sparsely observed water quality data by transferring knowledge from densely observed water quantity measurements.
\textsc{Capri} explicitly exploits the shared sensor topology to extract transferable spatial structure
via a graph-based module.
Simultaneously, domain-specific temporal Transformer layers are adopted to capture the distinct temporal dynamics of each domain.
It further integrates a diffusion probabilistic modeling process for time series imputation, together with alignment strategies, including spatial correlation alignment that enforces structural consistency across stations and frequency-domain temporal alignment that mitigates temporal distribution discrepancies between domains.
Our main contributions are summarized as follows:
\begin{itemize}[topsep=0pt,noitemsep,nolistsep,leftmargin=*]
    \item We formally identify and study the problem of \textbf{cross-domain spatial-temporal imputation}, 
    where densely observed quantity data serve as the source domain and sparsely observed quality indicators measured on the same monitoring network form the target domain.
    This cross-indicator scenario is common in environmental monitoring but remains underexplored.
    \item We propose a cross-domain conditional diffusion framework that integrates shared graph neural networks for spatial modeling and domain-specific Transformers for temporal modeling, enabling effective knowledge transfer through shared structure and alignment strategies.
    \item Experiments on three water quality indicators from one monitoring network show that our method achieves the best accuracy in most settings, with the clearest gains under block-wise missingness.
\end{itemize}

\section{Related Work}
\label{sec:related_work}

\subsection{Spatial-Temporal Imputation} 
Spatial-temporal imputation reconstructs missing sensor measurements by exploiting dependencies across both time and space, which are
complementary for accurate recovery in applications such as environmental monitoring, climate analysis, and urban sensing~\citep{rodriguez2021water, hayawi2025climate}.
Methods have evolved from classical statistical models to deep learning techniques.
Early efforts primarily model temporal dynamics using recurrent neural networks (RNNs) and their variants~\citep{cao2018brits, che2018recurrent}. More recent architectures incorporate attention mechanisms~\citep{du2023saits} to better model long-range temporal dependencies.
In parallel, spatial modeling is addressed through graph-based methods~\citep{cini2021filling}, where monitoring stations are represented as nodes and graph neural networks (GNNs) are employed to capture spatial correlations.

In addition to deterministic models, generative approaches have gained attention. Variational Autoencoders (VAEs)~\citep{fortuin2020gp} and Generative Adversarial Networks (GANs)~\citep{miao2021generative} learn latent distributions of missing values but often suffer from instability during training. Diffusion-based models have shown improved stability and generation quality by progressively denoising corrupted inputs~\citep{tashiro2021csdi, yang2024frequency, zhou2024mtsci}. PriSTI~\citep{liu2023pristi} and RDPI~\citep{liu2025rdpi} further extend diffusion models to the spatial-temporal domain by incorporating spatial priors.
Despite these advances, most existing spatial–temporal imputation methods are designed for a single domain and rely solely on the observations within that domain,
limiting their effectiveness under severe missingness.

\subsection{Spatial-Temporal Transfer Learning}
Knowledge transfer is essential for reducing data collection costs and improving learning efficiency in data-scarce environmental monitoring scenarios~\citep{liang2025imputation}. 
Prior research in domain adaptation and multi-task learning~\citep{he2023domain, ragab2023adatime, zhang2026survey, deng2022multi} provides useful insights for sharing temporal patterns and structural information across related domains. 
Adversarial approaches such as CoDATS~\citep{wilson2020multi} and SLARDA~\citep{ragab2022self} align feature distributions through shared encoders and discriminators.
Multi-task and multi-domain learning strategies~\citep{jin2022domain, zhang2024incmsr} capture common structures with shared modules while modeling domain-specific characteristics through separate heads. 
Several works also align temporal dynamics, e.g., AdvSKM~\citep{liu2021adversarial} and RAINCOAT~\citep{he2023domain}, which operate in the time or frequency domain to preserve trends and periodic patterns.
However, most methods focus on forecasting or classification with relatively complete data, ignoring spatial dependencies in sensor networks~\citep{jin2022selective, lu2022spatio} and the challenges of highly uneven missingness. 
In contrast, cross-domain spatial–temporal imputation requires simultaneously exploiting shared spatial topology for structural transfer while modeling domain-specific temporal dynamics. 
Recent works such as MTSCI~\citep{zhou2024mtsci} and CD$^2$-TSI~\citep{zhang2025cross} introduce alignment mechanisms across segments or domains, yet they generally assume similar temporal behaviors and do not fully leverage graph-based spatial relationships. 
These limitations motivate dedicated spatial–temporal transfer strategies that exploit both shared network topology and domain-specific temporal patterns for accurate imputation in sparsely observed water quality data.
\vskip 1em

\section{Preliminary}
\label{sec:preliminary}

\noindent\textbf{Problem Definition.}  
We study \textit{cross-domain spatial–temporal imputation} in environmental monitoring, aiming to recover missing values of sparsely observed \textit{target-domain} water quality indicators using related, densely observed \textit{source-domain} quantity indicators. 
Both domains are collected from the same monitoring stations with a shared sensor network, but exhibit distinct temporal dynamics and data completeness. 
Throughout this paper, ``cross-domain'' therefore refers to cross-indicator transfer within a single monitoring network, not to transfer across independent watersheds or sensor networks.
The source domain is used only during training, and the target indicator is imputed without concurrent source measurements at inference (source-free inference; Sec.~\ref{sec:objective}).

For each domain $p \in \{Src, Tgt\}$, observations are denoted as $\mathbf{X}_{p} \in \mathbb{R}^{N \times L}$, where $N$ is the number of monitoring stations and $L$ is the number of timestamps. 
The observation mask $\mathbf{M}_{p} \in \{0, 1\}^{N \times L}$ indicates observed entries ($\mathbf{M}_{n,l}=1$) and missing ones ($\mathbf{M}_{n,l}=0$).

\noindent\textbf{Terminology Clarification.} 
Throughout this paper, an \textbf{indicator} refers to a specific environmental attribute (e.g., discharge or nutrient concentrations) collected simultaneously at multiple stations. 


\noindent\textbf{Spatial Structure.}  
Spatial relationships are represented as a graph
$\mathcal{G} = (\mathcal{V}, \mathcal{E}, \mathbf{A})$.
$\mathcal{V} = \{v_1, \ldots, v_N\}$ denotes stations, 
$\mathcal{E}$ encodes hydrological connections, and 
$\mathbf{A} \in \mathbb{R}^{N \times N}$ is the adjacency matrix. 
We use a binary directed hydrological network: a directed edge $u \rightarrow v$ is added when station $v$ is the first retained downstream station of $u$ along the river network. No distance threshold, distance-based weighting, or geographic-proximity edges are used.
The spatial topology is shared across domains. 

\noindent\textbf{Masking for Training and Evaluation.}  
Since true missing values are unknown, we follow prior work
~\citep{tashiro2021csdi, liu2023pristi, yang2024frequency} and apply artificial masking during training and evaluation 
to simulate missingness. Let $\widetilde{\mathbf{X}}_p \in \mathbb{R}^{N \times L}$ denote the imputation target, which includes both the original missing values and the artificially masked ones,
with corresponding mask
$\widetilde{\mathbf{M}}_p \in \{0,1\}^{N \times L}$.

\section{Methodology}
\label{sec:method}

\begin{figure*}[ht]
\centering
\includegraphics[width=0.95\linewidth]{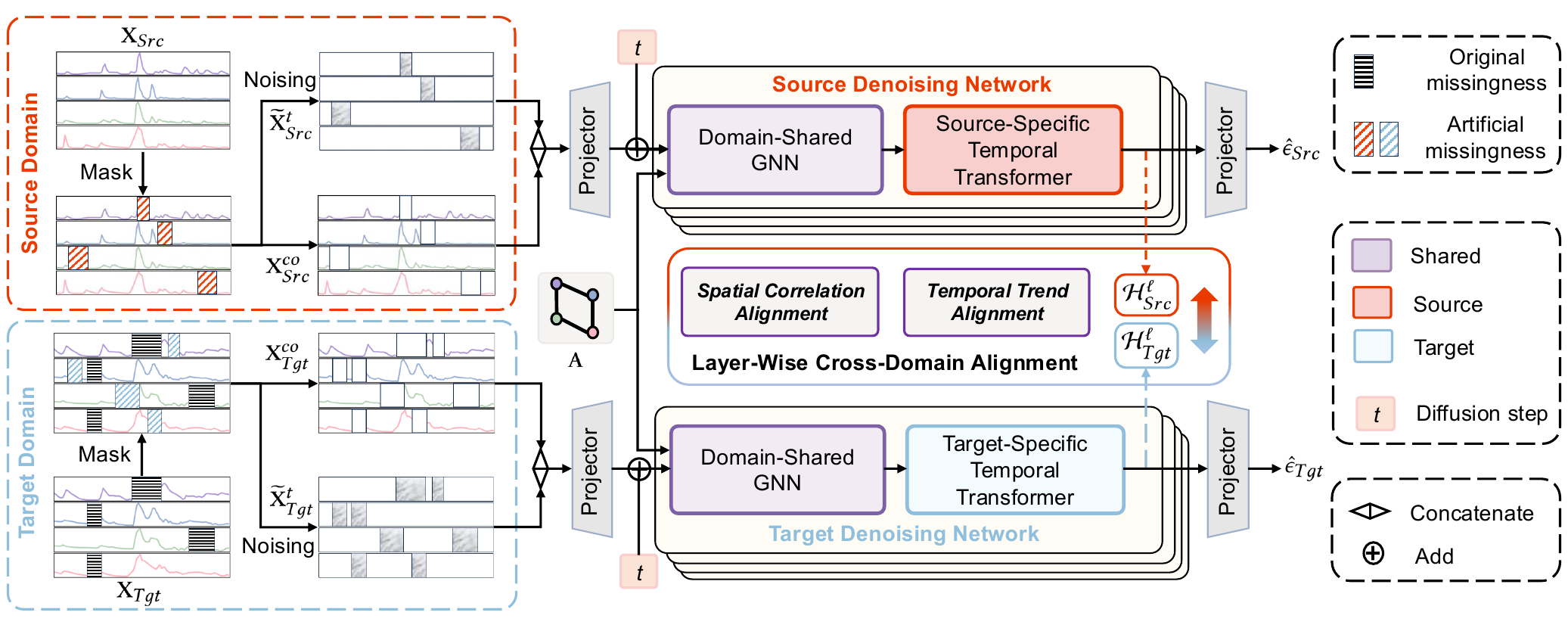} 
\vskip -1em
\caption{Overview of \textsc{Capri}. 
The model takes as input the conditional observations from the source domain $\mathbf{X}_{Src}^{co}$ and the target domain $\mathbf{X}_{Tgt}^{co}$, along with their respective noisy samples $\widetilde{\mathbf{X}}_{Src}^{t}$ and $\widetilde{\mathbf{X}}_{Tgt}^{t}$ at diffusion step $t$, and the adjacency matrix $\mathbf{A}$ encoding the spatial relationships within the sensor network.
Each residual block contains a shared spatial graph module, domain-specific temporal Transformers, and a layer-wise cross-domain alignment mechanism for spatial correlation and temporal trend alignment.}
\label{fig:framework}
\end{figure*}

\textsc{Capri} is a conditional diffusion framework for cross-domain spatial-temporal imputation of water quality data with missing values. 
It exploits the shared sensor network to learn spatial dependencies via a graph-based module, while domain-specific temporal dynamics are modeled with Transformer layers. 
To facilitate knowledge transfer, \textsc{Capri} introduces two alignment mechanisms: spatial correlation alignment for cross-domain spatial consistency, and temporal alignment to mitigate distribution discrepancies by capturing shared low-frequency trends. 
By integrating shared spatial modeling, domain-specific temporal modeling, and cross-domain alignment, \textsc{Capri} improves imputation accuracy.


\subsection{Conditional Diffusion Framework for Water-Quality Imputation}
We formulate water-quality imputation as a conditional generation problem using Denoising Diffusion Probabilistic Models (DDPMs)~\citep{ho2020denoising}. The model learns to reconstruct missing spatial-temporal values by predicting the noise injected into incomplete observations, conditioned on observed data and the sensor network topology.

\noindent\textbf{Forward Diffusion Process.}
The forward diffusion process gradually adds Gaussian noise to the missing target values $\widetilde{\mathbf{X}}^0$ over $T$ steps. 
{\footnotesize
\begin{equation}
\begin{aligned}
q\left(\widetilde{\mathbf{X}}^{1:T} \mid \widetilde{\mathbf{X}}^0\right) &= \prod_{t=1}^T q\left(\widetilde{\mathbf{X}}^t \mid \widetilde{\mathbf{X}}^{t-1}\right), \\
q\left(\widetilde{\mathbf{X}}^t \mid \widetilde{\mathbf{X}}^{t-1}\right) &= \mathcal{N}\left(\widetilde{\mathbf{X}}^t ; \sqrt{1-\beta_t} \widetilde{\mathbf{X}}^{t-1}, \beta_t \boldsymbol{I}\right),
\end{aligned}
\end{equation}
}
where $\beta_t$ is the noise level at step $t$. Using reparameterization, a noisy sample at any step $t$ is:
\begin{equation}
\widetilde{\mathbf{X}}^t = \sqrt{\bar{\alpha}_t} \widetilde{\mathbf{X}}^0 + \sqrt{1 - \bar{\alpha}_t} \epsilon,\quad \epsilon \sim \mathcal{N}(\mathbf{0}, \mathbf{I})
\label{eq:forward}
\end{equation}
with $\alpha_t = 1 - \beta_t$ and $\bar{\alpha}_t = \prod_{i=1}^t \alpha_i$. For sufficiently large $T$, $q\left(\widetilde{\mathbf{X}}^T \mid \widetilde{\mathbf{X}}^0\right)$ approaches a standard normal.

\noindent\textbf{Conditional Reverse Process.}
The reverse process reconstructs the missing targets by iteratively denoising $\widetilde{\mathbf{X}}^t$, conditioned on conditional observations $\mathbf{X}^{co}$  and the sensor network adjacency matrix $\mathbf{A}$:
\begin{equation}
p_\theta\left(\widetilde{\mathbf{X}}^{t-1} \mid \widetilde{\mathbf{X}}^t, \mathbf{X}^{co}, \mathbf{A} \right)=\mathcal{N}\left(\mu_\theta\left(\widetilde{\mathbf{X}}^t, \mathbf{X}^{co}, \mathbf{A}, t\right), \sigma_t^2 \boldsymbol{I}\right),
\label{eq:denoising}
\end{equation}
{\footnotesize
\begin{equation}
\mu_\theta = \frac{1}{\sqrt{\alpha_t}}\left(\widetilde{\mathbf{X}}^t - \frac{\beta_t}{\sqrt{1 - \bar{\alpha}_t}} \epsilon_\theta\left(\widetilde{\mathbf{X}}^t, \mathbf{X}^{co}, \mathbf{A}, t\right)\right),\quad
\sigma_t^2 = \frac{1 - \bar{\alpha}_{t-1}}{1 - \bar{\alpha}_t} \beta_t.
\label{eq:mean_std}
\end{equation}
}
Here, $\epsilon_\theta$ is a learnable network that predicts the injected noise $\epsilon$. The parameters are trained with:
\begin{equation}
\mathcal{L}(\theta)=\mathbb{E}_{\widetilde{\mathbf{X}}^0, \epsilon}\left\|\epsilon - \epsilon_\theta\left(\widetilde{\mathbf{X}}^t, \mathbf{X}^{co}, \mathbf{A}, t\right)\right\|^2.
\label{eq:ddpm_loss}
\end{equation}

This framework employs a noise prediction network to estimate the injected noise at each diffusion step. We next describe this network's design in Sec.~\ref{sec:denoising_network}, which enables effective imputation by leveraging cross-domain information in sensor networks.

\subsection{Cross-Domain Noise Prediction Network}
\label{sec:denoising_network}
To accurately impute missing values in a \textit{target domain} using a related \textit{source domain}, we design a noise prediction network tailored to cross-domain spatial–temporal dependencies over a shared graph.

Two key observations guide the design: (1) the graph topology is shared and provides transferable spatial structure, and (2) each domain exhibits distinct temporal dynamics due to different physical or measurement processes.
Accordingly, we use a shared spatial module to capture invariant dependencies and domain-specific temporal modules to model heterogeneous dynamics. This enables effective knowledge transfer while preserving domain-specific temporal patterns.

Let $\mathbf{X}_{Src}^{co}$ and $\mathbf{X}_{Tgt}^{co}$ denote conditional observations from source and target domains, respectively.
During the diffusion process at step $t$, their noisy versions are $\widetilde{\mathbf{X}}_{Src}^{t}$ and $\widetilde{\mathbf{X}}_{Tgt}^{t}$.
For each domain $p \in \{Src, Tgt\}$, the input representation is constructed as:
\begin{equation}
\mathcal{H}^{in}_{p} = \operatorname{Conv}\left(\mathbf{X}^{co}_{p} \| \widetilde{\mathbf{X}}^t_{p}\right) + \operatorname{Linear}(t_{emb})
\end{equation}
where $\operatorname{Conv}(\cdot)$ is a $1 \times 1$ convolution, $\|$ denotes concatenation operation, and $t_{emb}$ is the diffusion step embedding generated using sine-cosine encoding~\citep{vaswani2017attention} followed by a linear projection.

The model consists of $D$ stacked residual blocks, each containing a graph neural network for shared spatial modeling, a domain-specific Transformer layer for temporal dynamics, and a conditioning module.

\noindent\textbf{Shared Spatial Modeling.} 
The spatial relationships among stations are modeled via a graph neural network operating over a shared graph structure. 
By sharing this spatial module across domains, the model captures domain-invariant spatial dependencies and facilitates structural knowledge transfer from the source to the target domain.
In this work, we adopt the Diffusion Graph Convolution (DGC)~\citep{gasteiger2019diffusion}, which has been shown effective in modeling multi-hop spatial interactions.

The adjacency matrix $\mathbf{A}$ used in DGC includes both forward and backward diffusion directions, enabling the model to capture asymmetric spatial dependencies often observed in sensor networks and other real-world systems~\citep{liu2023pristi, liu2025rdpi}.
Formally, the spatial representation for each domain $p$ is computed as:
\begin{equation}
\begin{aligned}
\mathcal{H}^{spa}_p &= \operatorname{DGC}(\mathcal{H}^{in}_p, \mathbf{A}) \\
\operatorname{DGC}(\mathcal{H}, \mathbf{A}) &= \operatorname{MLP}\big(\text{Concat}[\mathcal{H}^{(0)}, \mathcal{H}^{(1)}, \dots, \mathcal{H}^{(K)}]\big)
\end{aligned}
\end{equation}
$\mathcal{H}^{(0)} = \mathcal{H}_{p}^{in}$ 
and $\mathcal{H}^{(k)}=\mathbf{A}\mathcal{H}^{(k-1)}$ recursively propagate features to the $k$-hop neighborhood. 
By concatenating multi-hop representations and projecting them through an MLP, the model integrates both local and long-range spatial interactions to produce final spatial features.


\noindent\textbf{Domain-Specific Temporal Modeling.}  
While spatial structure is shared, temporal dynamics can vary substantially~\citep{shao2024exploring, dong2024heterogeneity}. 
To capture this heterogeneity, we introduce domain-specific temporal modules:
\begin{equation}
\mathcal{H}^{tem}_p = \operatorname{Trm}_p(\mathcal{H}^{spa}_p)
\end{equation}
where $\operatorname{Trm}_p(\cdot)$ is a domain-specific Transformer that models temporal dependencies in each domain.

\noindent\textbf{Conditional Integration.} 
Each residual block $\ell$ also incorporates side information $\mathbf{S}_p$, which includes a time embedding via~\citep{vaswani2017attention}, learnable node embeddings $\mathbf{f} = \{\mathbf{f}_1, \dots, \mathbf{f}_N\}$, and a conditional mask $\mathbf{M}^{co}_p$ indicating missing positions. These are concatenated and passed through a convolution layer, then integrated into the residual block:
\begin{equation}
\mathcal{H}_{p}^{\ell, out} = \mathcal{H}_{p}^{tem} + \operatorname{Conv}(\mathbf{S}_{p})
\end{equation}
Here, $\mathcal{H}_{p}^{\ell,out}$ denotes the output of the $\ell$-th residual block for domain $p$, which
is then processed by a gated activation unit and split into a residual path and a skip connection. The residual is forwarded to the next layer, while the skip connection is collected.

After $D$ layers, all skip connections $\{\mathcal{H}^{\ell, \mathrm{skip}}_{p}\}_{\ell=1}^{D}$ are aggregated to form the final representation:
\begin{equation}
\mathcal{H}^{out}_p = \frac{1}{\sqrt{D}} \sum_{\ell=1}^{D} \mathcal{H}^{\ell, skip}_{p}
\end{equation}

We then apply a two-layer convolution projector to produce predicted noise $\hat{\epsilon}_{p}$ added at each diffusion step:
\begin{equation}
\hat{\epsilon}_p = \operatorname{Conv} \left(\operatorname{ReLU} \left( \operatorname{Conv}(\mathcal{H}^{out}_p) \right) \right)
\end{equation}
The overall architecture enables domain-specific temporal representation learning while leveraging shared spatial structures to promote effective cross-domain knowledge transfer.




\subsection{Cross-Domain Spatial-Temporal Alignment}  

While our architecture combines shared spatial and domain-specific temporal modeling, transferring spatial-temporal features across domains is nontrivial due to distribution discrepancies~\citep{wang2023sensor, wang2024fully, zhang2026survey}. Thus, explicit alignment is necessary to promote transferable patterns. Effective alignment should address two challenges:
(1) \textit{Leveraging shared spatial topology}: exploiting common spatial structure for structural transfer.
(2) \textit{Capturing domain-invariant temporal patterns}: focusing on transferable trends while avoiding domain-specific variations.

To this end, we introduce cross-domain spatial-temporal alignment to enforce structural and trend consistency between source and target domains. For each domain $p$ and block $\ell$, we extract representations $\mathcal{H}_p^\ell \in \mathbb{R}^{C \times N \times L}$ after spatial and temporal modules, which encodes both spatial and temporal dependencies ($C$ is the channel dimension). These representations are regularized via spatial correlation and frequency-based temporal alignment.

\subsubsection{Spatial Correlation Alignment} 
To leverage the shared spatial topology for knowledge transfer, we align correlation structures between spatial nodes in the \textit{source} and \textit{target} domains rather than raw values. Correlation matrices capture relative relationships between locations, which tend to be more stable and transferable~\citep{wang2023sensor, lin2025cats}. For example, strongly correlated sensors in the source domain typically remain correlated in the target domain despite differing magnitudes.

Given $\mathcal{H}_p^\ell$ for domain $p$ at block $\ell$, we compute a spatial correlation matrix $\mathcal{C}_p^\ell \in \mathbb{R}^{N \times N}$ that measures the correlation strength between each pair of spatial nodes in domain $p$:
\begin{equation}
\mathcal{C}_p^\ell[i,j] = \frac{1}{C \cdot L} \left\langle \bar{\mathcal{H}}_p^\ell[i], \bar{\mathcal{H}}_p^\ell[j] \right\rangle,
\quad
\bar{\mathcal{H}}_p^\ell[i] = \frac{\mathcal{H}_p^\ell[i] - \operatorname{mean}\left(\mathcal{H}_p^\ell[i]\right)}{\operatorname{std}\left(\mathcal{H}_p^\ell[i]\right)},
\label{eq:corr}
\end{equation}
where $\mathcal{H}_p^\ell[i]$ denotes the feature vector of node $i$ flattened across channels and time, the mean and standard deviation are taken over its $C \cdot L$ channel--time entries, and $\left\langle \cdot, \cdot \right\rangle$ is the inner product.
Because each node representation is centered and standardized before the inner product, $\mathcal{C}_p^\ell$ is a normalized node-to-node correlation matrix rather than an unnormalized Gram matrix, and it does not depend on the scale of each node's representation.
We align source and target correlations via:
\begin{equation}
\mathcal{L}_{spa} = \frac{1}{D} \sum_{\ell=1}^D \left\| \mathcal{C}_{Src}^\ell - \mathcal{C}_{Tgt}^\ell \right\|_F^2,
\label{eq:L_spa}
\end{equation}
where $\|\cdot\|_F$ is the Frobenius norm. This encourages consistent spatial relationships across domains, supporting effective structural transfer.
Unlike Deep CORAL~\citep{sun2016deep}, which aligns the $d \times d$ covariance between feature dimensions, $\mathcal{L}_{spa}$ aligns the $N \times N$ correlation between spatial stations, that is, the spatial dependency structure across domains.

\subsubsection{Temporal Trend Alignment}
Temporal patterns can differ in amplitude, phase, and local fluctuations. Direct time-domain alignment risks transferring domain-specific noise or distortions, which can degrade imputation performance~\citep{chen2024temporally, yang2024frequency}. To mitigate this, alignment is performed in the frequency domain, focusing on low-frequency components that capture global trends and periodic patterns shared across domains~\citep{xu2021fourier, zhang2022self}.

For each domain $p$ and layer $\ell$, we apply Fast Fourier Transform (FFT) along the temporal dimension of $\mathbf{H}_p^\ell$ to obtain its frequency spectrum:
\begin{equation}
\mathcal{F}_p^\ell = \operatorname{FFT}(\mathcal{H}_p^\ell) \in \mathbb{C}^{C \times N \times L}
\end{equation}

We retain the magnitude spectrum of the lowest $S$ frequencies, denoted $\mathcal{F}_{p,\text{low}}^\ell \in \mathbb{R}^{C \times N \times S}$, to represent periodic or slow-varying patterns~\citep{wu2021autoformer, zhou2022fedformer}. 
To measure similarity across domains, the low-frequency spectra are first normalized along channel and spatial dimensions. Let $\hat{\mathcal{F}}_p^\ell$ denote this $\ell_2$-normalized version of $\mathcal{F}_{p,\text{low}}^\ell$. The temporal alignment loss between normalized spectra of source and target domains is then computed as:
\begin{equation}
\mathcal{L}_{tem} = \frac{1}{D} \sum_{\ell=1}^D \left(1 - \operatorname{cos} (\hat{\mathcal{F}}_{Src}^\ell, \hat{\mathcal{F}}_{Tgt}^\ell) \right),
\label{eq:L_tem}
\end{equation}
where $\operatorname{cos}(\cdot, \cdot)$ denotes the cosine similarity. 
By aligning the low-frequency components, this mechanism mitigates distribution discrepancies between domains, encouraging the model to capture temporal patterns that are invariant across domains.  

Cross-domain spatial-temporal alignment thus enables the model to capture consistent spatial and temporal patterns, mitigating the impact of distribution discrepancies even under partial observations.

\subsection{Overall Cross-Domain Objective}
\label{sec:objective}
The training objective of \textsc{Capri} integrates noise prediction losses for both source and target domains with cross-domain alignment terms that regularize the spatial-temporal representations. 
\begin{equation}
\begin{aligned}
\mathcal{L}_{total} &= \mathcal{L}_{noise} + \lambda_{spa} \mathcal{L}_{spa} + \lambda_{tem} \mathcal{L}_{tem} \\
\mathcal{L}_{noise} &= \|\boldsymbol{\epsilon}_{Src} - \hat{\boldsymbol{\epsilon}}_{Src}\|^2 
+ \|\boldsymbol{\epsilon}_{Tgt} - \hat{\boldsymbol{\epsilon}}_{Tgt}\|^2
\end{aligned}
\label{eq:total_loss}
\end{equation}
where $\lambda_{spa}$ and $\lambda_{tem}$ balance the spatial and temporal alignment terms. The overall objective ensures that the learned representations capture transferable structural and temporal knowledge across domains, which is critical for accurate cross-domain imputation.

Algorithm~\ref{alg:CAPRI} summarizes both the training and inference procedures of the proposed cross-domain spatial–temporal imputation framework.

\noindent\textbf{Source-free inference.} The source domain is used only during training, through the source branch of the noise prediction network and the alignment terms $\mathcal{L}_{spa}$ and $\mathcal{L}_{tem}$. At inference, the reverse diffusion process uses only the observed target values $\mathbf{X}^{co}_{Tgt}$ and the shared graph $\mathbf{A}$ (Algorithm~\ref{alg:CAPRI}). Concurrent source measurements are therefore not required, and the source series need not be available or temporally aligned with the target series at deployment time. We adopt this setting to avoid a deployment-time dependency on a synchronized discharge stream. In practice, source measurements may be delayed, temporarily unavailable, or released on a different processing schedule from the target indicator.

\begin{algorithm}[!htbp]
\caption{\textsc{Capri} Algorithm}
\label{alg:CAPRI}
\footnotesize
\begin{algorithmic}[1]
\Require Source data $\mathbf{X}_{Src}, \mathbf{M}_{Src}$, target data
$\mathbf{X}_{Tgt}, \mathbf{M}_{Tgt}$, adjacency matrix $\mathbf{A}$, diffusion steps $T$, learning rate $\alpha$
\Ensure Trained model $\epsilon_\theta$ for cross-domain imputation

\State \textbf{Training Phase:}
\For{each training epoch}
    \For{each batch}
        \State Sample $t \sim \text{Uniform}(\{1, \ldots, T\})$ and $\boldsymbol{\epsilon}_{Src},
\boldsymbol{\epsilon}_{Tgt} \sim \mathcal{N}(\mathbf{0}, \mathbf{I})$

        \State {// Forward diffusion process}
        \State Add noise to missing values: $\widetilde{\mathbf{X}}_{Src}^{t}$ and $\widetilde{\mathbf{X}}_{Tgt}^{t}$ by Eq.~\ref{eq:forward}

        \State {// Cross-domain model forward pass}
        \State Store layer representations $\{\mathcal{H}_{Src}^{\ell},
\mathcal{H}_{Tgt}^{\ell}\}_{\ell=1}^{D}$ for alignment

        \State {// Noise prediction}
        \State $\hat{\boldsymbol{\epsilon}}_{Src} = \epsilon_\theta(\widetilde{\mathbf{X}}_{Src}^{t},
\mathbf{X}_{Src}^{co}, \mathbf{A}, t)$
        \State $\hat{\boldsymbol{\epsilon}}_{Tgt} = \epsilon_\theta(\widetilde{\mathbf{X}}_{Tgt}^{t},
\mathbf{X}_{Tgt}^{co}, \mathbf{A}, t)$

        \State {// Compute overall cross-domain objective}
        \State $\mathcal{L}_{noise} = \|\boldsymbol{\epsilon}_{Src} - \hat{\boldsymbol{\epsilon}}_{Src}\|^2 +
\|\boldsymbol{\epsilon}_{Tgt} - \hat{\boldsymbol{\epsilon}}_{Tgt}\|^2$  by Eq.~\ref{eq:total_loss}
        \State $\mathcal{L}_{spa}$ by Eq.~\ref{eq:L_spa}, $\mathcal{L}_{tem}$ by Eq.~\ref{eq:L_tem}
        \State $\mathcal{L}_{total} = \mathcal{L}_{noise} + \lambda_{spa} \mathcal{L}_{spa} + \lambda_{tem}
\mathcal{L}_{tem}$ by Eq.~\ref{eq:total_loss}

        \State {// Parameter update}
        \State $\theta \leftarrow \theta - \alpha \nabla_\theta \mathcal{L}_{total}$
    \EndFor
\EndFor

\State \textbf{Inference Phase:}
\State Initialize $\widetilde{\mathbf{X}}_{Tgt}^{T} \sim \mathcal{N}(\mathbf{0}, \mathbf{I})$ at missing
positions
\For{$t = T$ down to $1$}
      \State $\hat{\boldsymbol{\epsilon}} = \epsilon_\theta(\widetilde{\mathbf{X}}_{Tgt}^{t},
\mathbf{X}_{Tgt}^{co}, \mathbf{A}, t)$
      \State Perform denoising step by Eq.~\ref{eq:denoising} and Eq.~\ref{eq:mean_std}
\EndFor
\State \Return Imputed target data $\widetilde{\mathbf{X}}_{Tgt}^{0}$
\end{algorithmic}
\end{algorithm}

\section{Experiments}
\label{sec:experiment}
In this section, various experiments are designed and conducted on three real-world water quality datasets to comprehensively validate \textsc{Capri}. All three datasets come from the same monitoring network, so the experiments evaluate cross-indicator transfer within one hydrological system. The evaluation focuses on imputation accuracy, robustness to different missing data patterns, and the contribution of the main components. 


\subsection{Experimental Setting}

We evaluate our model on three real-world cross-domain datasets in hydrological systems.  
Each dataset contains daily measurements from USGS monitoring stations in the Western Lake Erie Basin (Maumee River Watershed)~\citep{Konrad2022}, along with the associated network topology, all publicly available from the USGS Water Quality Data Portal\footnote{\url{https://www.waterqualitydata.us/}}.  
Statistics of the datasets are summarized in Table~\ref{tab:datasets}.
More dataset details are provided in App.~\ref{sec:dataset_details}.



The evaluation considers three cross-domain settings, where daily discharge (Q) serves as the source domain and water quality indicators as targets: Q→SSC (Suspended Sediment Concentration; 20 stations, Apr 15, 2015–Sep 30, 2022), Q→NO3 (Nitrate; 12 stations, same period), and Q→TP (Total Phosphorus; 12 stations, same period).

Following prior work~\citep{tashiro2021csdi,liu2023pristi,yang2024frequency}, each dataset is split into training, validation, and test sets with a 70\%/10\%/20\% ratio.
The split is chronological and is applied to the raw time axis before window extraction. Windows of length $L=16$ are then extracted within each split, with stride 1 for training and validation and stride 16 for testing, so no window crosses a split boundary and no timestamp is shared across splits.
Following the preprocessing convention of CSDI~\citep{tashiro2021csdi}, each station is normalized with the mean and standard deviation of its observed values over the full series, and the same preprocessing is applied to all methods. Split details are given in App.~\ref{sec:split}.

\begin{table}[!t]
\caption{Statistical details of datasets.}
\centering
\label{tab:datasets}
\scalebox{0.8}{ 
\setlength{\tabcolsep}{1.1pt} 
\renewcommand{\arraystretch}{1.2} 
\fontsize{9}{11}\selectfont 
\begin{tabular}{ccccccc}
\toprule
\multirow{2.5}{*}{\diagbox[width=2.5cm]{Statistics}{Dataset}} & \multicolumn{2}{c}{Q→SSC} & \multicolumn{2}{c}{Q→NO3} & \multicolumn{2}{c}{Q→TP} \\
\cmidrule(lr){2-3} \cmidrule(lr){4-5} \cmidrule(lr){6-7}
 & Q & SSC & Q & NO3 & Q & TP \\
\midrule
Samples & 2726 & 2726 & 2726 & 2726 & 2726 & 2726 \\
Length & 16 & 16 & 16 & 16 & 16 & 16 \\
Stations & 20 & 20 & 12 & 12 & 12 & 12 \\
Original Missing Rate & 0\% & 19.99\% & 0\% & 10.75\% & 0\% & 10.76\% \\
\bottomrule
\end{tabular}
} 
\end{table}

\noindent\textbf{Evaluation Metrics.}
We report Root Mean Squared Error (RMSE) and Mean Absolute Error (MAE) for deterministic imputation, and Continuous Ranked Probability Score (CRPS) for probabilistic evaluation. RMSE and MAE measure errors between imputed values and ground truth, while CRPS evaluates the alignment between predicted distributions and observations.

\noindent\textbf{Masking Strategy.}
As ground truth for real missing values is unavailable, we simulate two missing data patterns during evaluation: (1) \textit{Point missing:} 20$\%$ of observed values are randomly masked, and (2) \textit{Block missing:} following PriSTI~\citep{liu2023pristi}, the mask is generated on the full series before window extraction. Each timestamp of each station starts a missing block with probability $p=0.0015$ (i.e., 0.15\%), the block length of each station is sampled uniformly from $\{L/2,\dots,2L-1\}$ (8 to 31 timestamps for $L=16$), blocks that run past the end of the series are clipped, and 5\% of values are additionally masked at random. Pseudocode is given in App.~\ref{sec:mask_pseudocode}. During training, self-supervised learning is performed using two masking strategies: (1) \textit{Point strategy:} A random proportion $r$ ($r \in [0\%, 100\%]$) of observed values is masked; (2) \textit{Block strategy:} A random subsequence of length in $[L/2, L]$ is masked, with an additional 5\% of values randomly selected.

\noindent\textbf{Baselines.}
We compare \textsc{Capri} with two groups of methods: 
(1) transfer learning-based time series methods,
and (2) representative spatial-temporal imputation methods.
The first group includes CORAL~\citep{sun2016deep}, CDAN~\citep{long2018conditional}, DIRT-T~\citep{shu2018dirt}, AdvSKM~\citep{liu2021adversarial}, CoTMix~\citep{eldele2023contrastive}, and CD$^2$-TSI~\citep{zhang2025cross}, which aim to improve temporal or distributional consistency across heterogeneous time series.
As most of these methods are originally designed for classification or forecasting, we adapt them to the imputation setting by applying their alignment objectives to the same backbone architecture, ensuring a controlled and fair comparison.
Here, ``same backbone'' means the conditional diffusion imputation architecture of \textsc{Capri} (App.~\ref{sec:impl_details}). For these baselines we use the method-specific adaptation settings from their implementations; CD$^2$-TSI uses its released implementation.
The second group includes BRITS~\citep{cao2018brits}, GP-VAE~\citep{fortuin2020gp}, US-GAN~\citep{miao2021generative}, TimesNet~\citep{wu2022timesnet}, SAITS~\citep{du2023saits}, GRIN~\citep{cini2021filling}, and diffusion-based models such as CSDI~\citep{tashiro2021csdi}, PriSTI~\citep{liu2023pristi}, and FGTI~\citep{yang2024frequency}, covering deterministic, probabilistic, and generative strategies. Diffusion-based models use official code, while others follow PyPOTS\footnote{\url{https://github.com/WenjieDu/PyPOTS}} and GRIN\footnote{\url{https://github.com/Graph-Machine-Learning-Group/grin}}.

\noindent\textbf{Information Settings.} \textsc{Capri} uses source-free inference (Sec.~\ref{sec:objective}). To separate simple exposure to the source signal from \textsc{Capri}'s transfer mechanism, we also evaluate three source-utilization variants built on the same backbone (App.~\ref{sec:source_util}). \emph{Channel concatenation} adds concurrent Q as an extra input channel, and \emph{station concatenation} appends the discharge series as additional always-observed spatial variables; both keep Q at inference (source-available inference). \emph{Condition on source} conditions the denoising network on real Q during training but sets the source channel to zero at inference, and serves as a source-removal diagnostic. The clean source-free controls are the target-only and no-alignment variants in App.~\ref{sec:controls}.

\begin{table*}[!t]
\caption{Overall performance comparison (mean $\pm$ std). Bold scores denote the best results among all methods,
while underlined values denote the second-best results among all methods.}
\newcommand{\mstd}[2]{#1\std{#2}}
\setlength{\tabcolsep}{2pt}
\renewcommand{\arraystretch}{1.02}

\resizebox{\textwidth}{!}{
\begin{tabular}{lcccccccccccc}
\toprule
\multirow{4}{*}{\textbf{Method}} 
& \multicolumn{4}{c}{\textbf{Q→SSC}}  
& \multicolumn{4}{c}{\textbf{Q→NO3}} 
& \multicolumn{4}{c}{\textbf{Q→TP}} \\
& \multicolumn{2}{c}{\textbf{Block}} 
& \multicolumn{2}{c}{\textbf{Point}} 
& \multicolumn{2}{c}{\textbf{Block}} 
& \multicolumn{2}{c}{\textbf{Point}} 
& \multicolumn{2}{c}{\textbf{Block}} 
& \multicolumn{2}{c}{\textbf{Point}} \\
\cmidrule(lr){2-3} \cmidrule(lr){4-5} 
\cmidrule(lr){6-7} \cmidrule(lr){8-9} 
\cmidrule(lr){10-11} \cmidrule(lr){12-13}
& \textbf{RMSE} & \textbf{MAE}
& \textbf{RMSE} & \textbf{MAE}
& \textbf{RMSE} & \textbf{MAE}
& \textbf{RMSE} & \textbf{MAE}
& \textbf{RMSE} & \textbf{MAE}
& \textbf{RMSE} & \textbf{MAE} \\
\midrule
AdvSKM & \mstd{43.4643}{0.5383} & \mstd{15.2928}{0.2425} & \mstd{47.9733}{0.6841} & \mstd{13.0602}{0.3140} & 0.7180{\scriptsize$\pm$0.0349} & 0.3450{\scriptsize$\pm$0.0132} & 0.4477{\scriptsize$\pm$0.0059} & 0.1947{\scriptsize$\pm$0.0016}
& 0.0742{\scriptsize$\pm$0.0016} & 0.0304{\scriptsize$\pm$0.0009} & \textbf{0.0699{\scriptsize$\pm$0.0010}} & \textbf{0.0225{\scriptsize$\pm$0.0002}} \\
CDAN   & \mstd{44.3942}{0.6744} & \mstd{15.1952}{0.1441} & \mstd{47.6724}{0.7995}& \mstd{13.0044}{0.0923} & 0.7049{\scriptsize$\pm$0.0196} & 0.3485{\scriptsize$\pm$0.0073} & 0.4595{\scriptsize$\pm$0.0077} & 0.1972{\scriptsize$\pm$0.0018}
& 0.0749{\scriptsize$\pm$0.0009} & 0.0309{\scriptsize$\pm$0.0006} & 0.0703{\scriptsize$\pm$0.0005} & 0.0227{\scriptsize$\pm$0.0002} \\
CORAL  & \mstd{44.1308}{0.9641} & \mstd{15.5915}{0.1979} & \mstd{47.8285}{0.9694} & \underline{\mstd{12.9554}{0.2838}} & 0.6997{\scriptsize$\pm$0.0291} & 0.3414{\scriptsize$\pm$0.0058} & 0.4541{\scriptsize$\pm$0.0075} & 0.1970{\scriptsize$\pm$0.0020}
& 0.0727{\scriptsize$\pm$0.0009} & 0.0302{\scriptsize$\pm$0.0009} & 0.0703{\scriptsize$\pm$0.0009} & \underline{0.0226{\scriptsize$\pm$0.0002}} \\
CoTMix & \mstd{46.9387}{1.1050} & \mstd{16.0160}{0.6238} & \mstd{48.6604}{1.2406} & \mstd{13.1023}{0.3373} & 0.7417{\scriptsize$\pm$0.0220} & 0.3740{\scriptsize$\pm$0.0074} & 0.4612{\scriptsize$\pm$0.0075} & 0.2075{\scriptsize$\pm$0.0027}
& 0.0747{\scriptsize$\pm$0.0020} & 0.0328{\scriptsize$\pm$0.0006} & 0.0705{\scriptsize$\pm$0.0003} & 0.0238{\scriptsize$\pm$0.0002} \\
DIRT   & \mstd{43.3728}{1.0172} & \mstd{15.1958}{0.2584} & \mstd{49.0627}{0.6264} & \mstd{13.1907}{0.3168} & \mstd{0.7057}{0.0327} & \mstd{0.3484}{0.0172} & \underline{\mstd{0.4468}{0.0077}} & \underline{\mstd{0.1941}{0.0028}} & \mstd{0.0766}{0.0019} & \mstd{0.0314}{0.0003} & \underline{\mstd{0.0701}{0.0008}} & \textbf{\mstd{0.0225}{0.0003}} \\
CD$^2$-TSI & \underline{\mstd{42.9831}{0.9463}} & \underline{\mstd{14.8902}{0.1893}} & \underline{\mstd{47.3513}{0.7601}} & \mstd{13.0738}{0.1499} & \underline{\mstd{0.6833}{0.0232}} & \underline{\mstd{0.3405}{0.0085}} & \mstd{0.4540}{0.0072} & \mstd{0.1987}{0.0010}
& \mstd{0.0772}{0.0023} & \mstd{0.0310}{0.0010} & \mstd{0.0703}{0.0011} & \mstd{0.0231}{0.0004} \\
\midrule
BRITS  & \mstd{62.4826}{1.1196} & \mstd{22.2681}{1.0054} & \mstd{64.4105}{1.7673} & \mstd{20.7347}{1.4227} & 1.6343\std{0.0162} & 0.9594\std{0.0026} & 0.7616\std{0.0147} & 0.3802\std{0.0071}
& 0.2558\std{0.0006} & 0.0790\std{0.0001} & 0.2856\std{0.0025} & 0.0519\std{0.0004} \\
GP-VAE & \mstd{77.8404}{0.6032} & \mstd{36.0017}{0.6553} & \mstd{78.0827}{1.4427} & \mstd{33.5616}{0.8162} & 1.8366\std{0.0086} & 1.1306\std{0.0045} & 1.7510\std{0.0191} & 0.9949\std{0.0072}
& 0.2611\std{0.0016} & 0.0932\std{0.0036} & 0.2710\std{0.0155} & 0.0840\std{0.0006} \\
US-GAN & \mstd{60.8894}{0.8642} & \mstd{23.5408}{0.6801} & \mstd{63.0035}{1.2416} & \mstd{26.5635}{0.8033} & 1.6676\std{0.0016} & 1.0086\std{0.0139} & 0.7680\std{0.0109} & 0.3818\std{0.0035}
& 0.2501\std{0.0013} & 0.0796\std{0.0007} & 0.2604\std{0.0027} & 0.0481\std{0.0002} \\
TimesNet & \mstd{69.8935}{0.3657} & \mstd{28.3704}{0.2689} & \mstd{75.6040}{0.4636} & \mstd{31.5056}{0.4360} & 1.7735\std{0.0303} & 1.0716\std{0.0173} & 1.1982\std{0.0137} & 0.6913\std{0.0234}
& 0.2536\std{0.0012} & 0.0825\std{0.0013} & 0.2671\std{0.0044} & 0.0643\std{0.0016} \\
SAITS & \mstd{61.0625}{0.5390} & \mstd{22.0297}{0.3092} & \mstd{64.3963}{0.3452} & \mstd{20.2894}{0.4198} & 1.6702\std{0.0218} & 0.9713\std{0.0262} & 1.0321\std{0.0168} & 0.5567\std{0.0117}
& 0.2491\std{0.0011} & 0.0771\std{0.0016} & 0.2661\std{0.0067} & 0.0549\std{0.0003} \\
GRIN  & \mstd{50.4083}{0.5930} & \mstd{21.7128}{0.3916} & \mstd{55.6826}{0.4029} & \mstd{17.4875}{0.3610} & \mstd{1.3706}{0.0471} & \mstd{0.5673}{0.0302} & \mstd{0.6572}{0.0084} & \mstd{0.2384}{0.0059} & \mstd{0.0751}{0.0043} & \mstd{0.0317}{0.0009} & \mstd{0.0798}{0.0057} & \mstd{0.0352}{0.0006} \\
CSDI  & \mstd{44.2405}{0.7230} & \mstd{15.3202}{0.3856} & \mstd{48.7835}{0.8297} & \mstd{13.2554}{0.2806} & \mstd{0.7120}{0.0124} & \mstd{0.3427}{0.0082} & \mstd{0.4541}{0.0036} & \mstd{0.1964}{0.0015}
& \mstd{0.0755}{0.0018} & \mstd{0.0311}{0.0005} & \mstd{0.0704}{0.0006} & \textbf{\mstd{0.0225}{0.0001}} \\
FGTI  & \mstd{47.2408}{1.1206} & \mstd{16.1121}{0.3417} & \mstd{48.9219}{0.7672} & \mstd{14.3317}{0.1007} & \mstd{0.7693}{0.0405} & \mstd{0.3630}{0.0144} & \mstd{0.4554}{0.0067} & \mstd{0.1970}{0.0035}& \underline{\mstd{0.0693}{0.0011}} & \underline{\mstd{0.0300}{0.0004}} & \mstd{0.0727}{0.0023} & \mstd{0.0236}{0.0003} \\
PriSTI & \mstd{43.0581}{0.6718} & \mstd{15.3938}{0.3747} & \mstd{48.8357}{0.3087} & \mstd{14.4972}{0.1025} & \mstd{0.7666}{0.0128} & \mstd{0.3559}{0.0105} & \mstd{0.4584}{0.0093} & \mstd{0.1988}{0.0020}
& \mstd{0.0771}{0.0026} & \mstd{0.0319}{0.0012} & \mstd{0.0727}{0.0009} & \mstd{0.0233}{0.0005} \\
\midrule
\textsc{Capri}  
& \textbf{\mstd{39.1185}{1.0776}} & \textbf{\mstd{14.3637}{0.2862}}
& \textbf{\mstd{46.7664}{0.4416}} & \textbf{\mstd{12.6988}{0.1597}}
& \textbf{\mstd{0.6513}{0.0198}} & \textbf{\mstd{0.3227}{0.0069}}
& \textbf{\mstd{0.4418}{0.0084}} & \textbf{\mstd{0.1913}{0.0018}}
& \textbf{\mstd{0.0676}{0.0014}} & \textbf{\mstd{0.0295}{0.0005}}
& \mstd{0.0712}{0.0009} & \mstd{0.0234}{0.0003} \\
\bottomrule
\end{tabular}
}
\vskip -1em
\label{tab:overall}
\end{table*}

\noindent\textbf{Implementation Details.} 
We train for 200 epochs using the Adam optimizer, with a batch size of 16.
The initial learning rate is set to 1e-3 and decayed to 1e-4 and 1e-5 at 75\% and 90\% of the total training epochs, respectively. 
We adopt 4 stacked residual layers ($D$), each with 64 hidden channels ($C$).
The temporal modules use 8 attention heads, while the shared spatial module employs $K=2$ hops.
For the diffusion process, we adopt a quadratic noise schedule~\citep{tashiro2021csdi,liu2023pristi} with $\beta_1=1\mathrm{e}{-4}$, $\beta_T=0.5$, and 50 diffusion steps. 
For temporal alignment, we retain the lowest $S=\lfloor L/4 \rfloor$ frequencies ($S=4$ for $L=16$), an empirically supported default (App.~\ref{sec:freq}).
All results are averaged over 5 runs.

\subsection{Overall Performance}
Table~\ref{tab:overall} reports imputation performance on three cross-domain datasets under both block-wise and point-wise missingness. \textsc{Capri} achieves the lowest RMSE in five of the six settings, with the clearest gains under block-wise missingness.

Recent diffusion-based models (CSDI, PriSTI, FGTI) show notable improvements over earlier methods, especially under block-wise missingness. However, they are applied to each target indicator independently and fail to exploit cross-domain relationships at shared stations. In contrast, \textsc{Capri} enables cross-domain transfer through joint spatial-temporal modeling and alignment. Averaged over all six settings, including the one where it is not the best, \textsc{Capri} improves over the strongest baseline of each setting by 2.77\% in RMSE and 1.64\% in MAE, with maximum gains of 8.99\% (Q→SSC block RMSE) and 5.23\% (Q→NO3 block MAE); per-setting values are listed in App.~\ref{sec:significance}.
Paired significance tests are reported in App.~\ref{sec:significance}.

Transfer learning baselines outperform single-domain methods by leveraging related domains. However, most are designed for classification or forecasting and do not explicitly model spatial or temporal structures required for imputation, limiting their performance. For example, in the Q→SSC block-wise setting, these methods report RMSEs above 42.9, while \textsc{Capri} achieves 39.1185 (8.99\%–16.67\% improvement). Among them, CD$^2$-TSI performs best due to strong temporal modeling but lacks spatial modeling, which is explicitly captured in \textsc{Capri}.

In the Q→TP point-wise setting, \textsc{Capri} is not the best method (RMSE 0.0712 vs.\ 0.0699 for AdvSKM), while it surpasses all baselines under block-wise masking.
A magnitude-stratified error analysis of this setting is given in App.~\ref{sec:tp_analysis}.

For the probabilistic methods, CRPS shows the same pattern (App.~\ref{sec:crps}): \textsc{Capri} has the lowest CRPS in five of the six settings, and CD$^2$-TSI is best on Q→TP point (0.0656 vs.\ 0.0696).
Simple source-utilization variants, including two that keep Q available at inference, do not match \textsc{Capri} under block missingness (App.~\ref{sec:source_util}).
Overall, \textsc{Capri} achieves the best results in most settings, with the clearest gains under block missingness.



\subsection{Sensitivity Analysis}
We evaluate the sensitivity of \textsc{Capri} to missing rates and masking strategies, assessing robustness under varying observation completeness and training–testing mismatch.

\subsubsection{Missing Rate}
\begin{figure}[ht]
\centering
\includegraphics[width=0.75\linewidth]{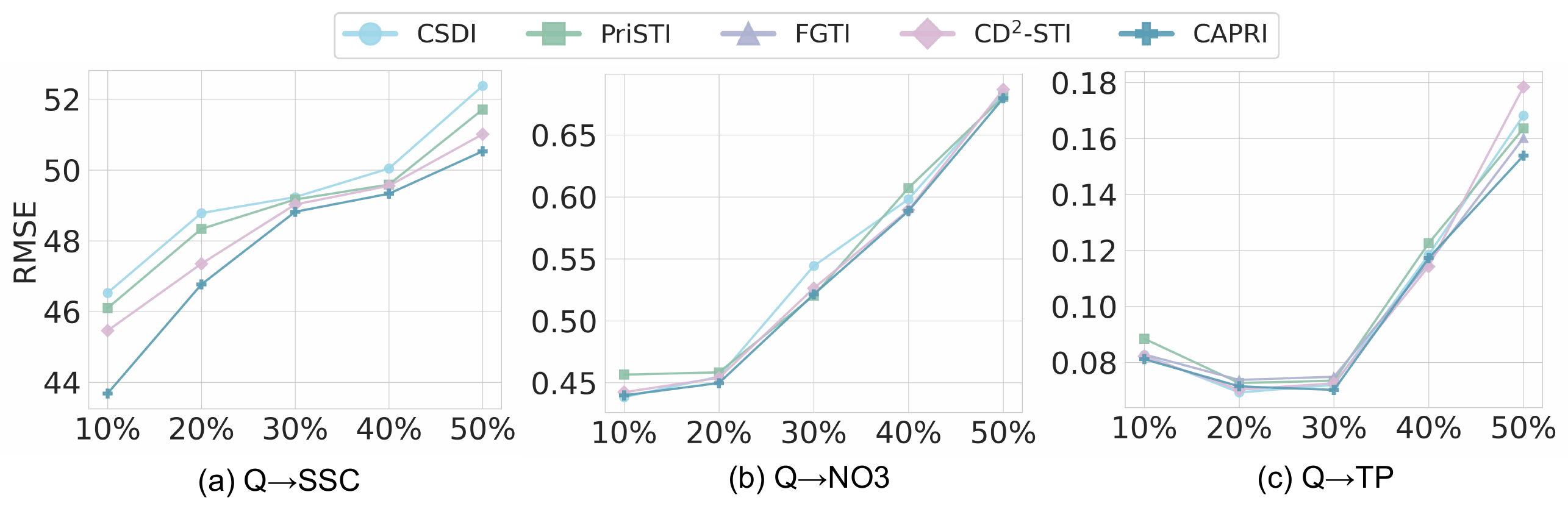} 
\vskip -1em
\caption{The imputation results under different missing rates.}
\vskip -1em
\label{fig:Sensitivity}
\end{figure}

We test missing rates $\{10\%, 20\%, 30\%, 40\%, 50\%\}$. 
As shown in Fig.~\ref{fig:Sensitivity}, performance degrades as missingness increases, with CSDI and PriSTI showing sharper drops on Q→SSC at high rates (40\%–50\%). 
\textsc{Capri} achieves the lowest RMSE at most missing rates, most clearly on Q→SSC, benefiting from dense water quantity observations and temporal alignment that preserves global trends; on Q→TP, CSDI or CD$^2$-TSI is slightly better at some rates.
We further extend the analysis to 70\%, 80\%, and 90\% missingness for CSDI, PriSTI, CD$^2$-TSI, and \textsc{Capri} (App.~\ref{sec:high_missing}).
\vskip -1em

\subsubsection{Missing Pattern}
We consider two cross-pattern settings: \textbf{Point $\rightarrow$ Block} (train on point-wise, test on block-wise) and \textbf{Block $\rightarrow$ Point}. These simulate distribution shifts between training and deployment.
Table~\ref{tab:masking_strategies} shows that \textsc{Capri} achieves the best results under both mismatched patterns, except for Q→TP under Block $\rightarrow$ Point, where CSDI and CD$^2$-TSI are better. 

Overall, \textsc{Capri} remains robust across most missing rates and masking patterns.




\begin{table}[!t]
\centering
\caption{Performance comparison of different missing patterns during training and testing (mean $\pm$ std over 5 runs).}
\setlength{\tabcolsep}{3pt}
\resizebox{\textwidth}{!}{
\begin{tabular}{ccccc ccc ccc}
\toprule
\multirow{2}{*}{\textbf{Setting}} & 
\multirow{2}{*}{\textbf{Method}} & 
\multicolumn{3}{c}{\textbf{Q→SSC}} & 
\multicolumn{3}{c}{\textbf{Q→NO3}} & 
\multicolumn{3}{c}{\textbf{Q→TP}} \\
\cmidrule(lr){3-5} \cmidrule(lr){6-8} \cmidrule(l){9-11}
& & \textbf{RMSE} & \textbf{MAE} & \textbf{CRPS}
& \textbf{RMSE} & \textbf{MAE} & \textbf{CRPS}
& \textbf{RMSE} & \textbf{MAE} & \textbf{CRPS} \\
\midrule
\multirow{5}{*}{\makecell{\textbf{Point} \\ $\downarrow$ \\ \textbf{Block}}}
& CSDI & \ms{44.2755}{1.3703} & \ms{15.1982}{0.3436} & \ms{0.1769}{0.0044} & \ms{0.7050}{0.0197} & \ms{0.3412}{0.0072} & \ms{0.0670}{0.0015} & \ms{0.0761}{0.0006} & \ms{0.0307}{0.0001} & \ms{0.0861}{0.0004} \\ 
& PriSTI & \ms{44.7801}{2.6181} & \ms{15.6931}{0.4800} & \ms{0.1853}{0.0066} & \ms{0.7021}{0.0126} & \ms{0.3517}{0.0013} & \ms{0.0705}{0.0002} & \ms{0.0748}{0.0014} & \ms{0.0296}{0.0010} & \ms{0.0822}{0.0035} \\ 
& FGTI & \ms{46.7467}{2.4112} & \ms{15.7984}{0.5921} & \ms{0.1947}{0.0065} & \ms{1.4118}{0.0225} & \ms{0.4594}{0.0120} & \ms{0.0876}{0.0030} & \ms{0.0724}{0.0014} & \ms{0.0286}{0.0005} & \ms{0.0820}{0.0022} \\ 
& CD$^2$-TSI & \ms{42.3519}{1.4933} & \ms{14.9009}{0.1192} & \ms{0.1745}{0.0013} & \ms{0.6902}{0.0123} & \ms{0.3358}{0.0112} & \ms{0.0657}{0.0021} & \ms{0.0743}{0.0029} & \ms{0.0307}{0.0006} & \ms{0.0836}{0.0014} \\ 
& \textsc{Capri} & \textbf{\ms{40.7301}{1.4767}} & \textbf{\ms{14.6343}{0.3658}} & \textbf{\ms{0.1709}{0.0037}} & \textbf{\ms{0.6659}{0.0096}} & \textbf{\ms{0.3255}{0.0031}} & \textbf{\ms{0.0634}{0.0006}} & \textbf{\ms{0.0699}{0.0041}} & \textbf{\ms{0.0284}{0.0013}} & \textbf{\ms{0.0817}{0.0024}} \\ 
\midrule
\multirow{5}{*}{\makecell{\textbf{Block} \\ $\downarrow$ \\ \textbf{Point}}}
& CSDI & \ms{49.1607}{0.7427} & \ms{13.5191}{0.1441} & \ms{0.1766}{0.0028} & \textbf{\ms{0.4572}{0.0022}} & \ms{0.2065}{0.0011} & \ms{0.0428}{0.0002} & \textbf{\ms{0.0724}{0.0003}} & \ms{0.0238}{0.0004} & \ms{0.0703}{0.0008} \\ 
& PriSTI & \ms{50.2468}{0.4704} & \ms{14.8867}{0.3164} & \ms{0.1991}{0.0062} & \ms{0.4639}{0.0133} & \ms{0.2093}{0.0040} & \ms{0.0437}{0.0009} & \ms{0.0749}{0.0015} & \ms{0.0245}{0.0009} & \ms{0.0734}{0.0018} \\ 
& FGTI & \ms{53.6767}{0.5209} & \ms{15.5481}{0.1841} & \ms{0.2081}{0.0031} & \ms{0.5961}{0.0207} & \ms{0.2194}{0.0109} & \ms{0.0444}{0.0024} & \ms{0.0730}{0.0010} & \ms{0.0300}{0.0005} & \ms{0.0853}{0.0021} \\ 
& CD$^2$-TSI & \ms{48.9398}{1.3690} & \ms{13.2956}{0.1533} & \ms{0.1741}{0.0021} & \ms{0.4637}{0.0017} & \ms{0.2070}{0.0006} & \ms{0.0430}{0.0003} & \ms{0.0725}{0.0016} & \textbf{\ms{0.0237}{0.0006}} & \textbf{\ms{0.0696}{0.0017}} \\ 
& \textsc{Capri} & \textbf{\ms{47.7444}{1.0181}} & \textbf{\ms{13.0730}{0.1262}} & \textbf{\ms{0.1702}{0.0017}} & \ms{0.4616}{0.0052} & \textbf{\ms{0.2056}{0.0021}} & \textbf{\ms{0.0425}{0.0003}} & \ms{0.0742}{0.0010} & \ms{0.0254}{0.0005} & \ms{0.0741}{0.0004} \\ 
\bottomrule
\end{tabular}
}
\vskip -1em
\label{tab:masking_strategies}
\end{table}

\subsection{Ablation Study}
\label{sec:ablation}
We evaluate key components of \textsc{Capri} (Table~\ref{tab:ablation}). The ablations include:
\textbf{(1) w/o S.G.}: replacing the shared spatial graph with domain-specific ones;  
\textbf{(2) w/o $L_{spa}$}: removing spatial alignment;  
\textbf{(3) w/o $L_{tem}$}: removing temporal alignment;  
\textbf{(4) w/ GCN}: replacing diffusion graph convolution with a standard GCN~\citep{KipfW17}.  

Removing the shared graph (w/o S.G.) causes a clear performance drop, especially on Q→NO3 under block missing (RMSE 0.6513→0.8246), highlighting the importance of shared spatial modeling.  
Removing $L_{spa}$ increases RMSE in all six settings (e.g., Q→SSC block 39.1185→41.8396), indicating that spatial alignment improves generalization. Removing $L_{tem}$ also increases RMSE in all six settings, most clearly under block missingness (e.g., Q→SSC 39.1185→41.4097 and Q→TP 0.0676→0.0729); under point missingness, the differences on Q→SSC and Q→NO3 are within one standard deviation (e.g., Q→NO3 0.4418$\pm$0.0084 vs.\ 0.4430$\pm$0.0102).  
Replacing DGC with GCN yields slightly worse results, suggesting DGC better captures structured spatial dependencies, though the overall framework remains robust. Overall, the results support each component of \textsc{Capri}, with the clearest effects under block missingness.
We further compare \textsc{Capri} with same-backbone controls (target-only training, source--target training without alignment, and a shared temporal Transformer) and with alternative spatial alignment forms in App.~\ref{sec:controls}.

\begin{table}[!t]
\centering
\caption{Ablation study of \textsc{Capri} (mean $\pm$ std over 5 runs). Bold marks the best result in each column.}
\setlength{\tabcolsep}{3pt}
\resizebox{\textwidth}{!}{
\begin{tabular}{ccccc ccc ccc}
\toprule
\multirow{2}{*}{} & 
\multirow{2}{*}{\textbf{Method}} & 
\multicolumn{3}{c}{\textbf{Q→SSC}} & 
\multicolumn{3}{c}{\textbf{Q→NO3}} & 
\multicolumn{3}{c}{\textbf{Q→TP}} \\
\cmidrule(lr){3-5} \cmidrule(lr){6-8} \cmidrule(l){9-11}
& & \textbf{RMSE} & \textbf{MAE} & \textbf{CRPS} 
& \textbf{RMSE} & \textbf{MAE} & \textbf{CRPS} 
& \textbf{RMSE} & \textbf{MAE} & \textbf{CRPS} \\
\midrule
\multirow{5}{*}{\textbf{Block}}
& w/o S.G. & \ms{41.5596}{1.3862} & \ms{14.8973}{0.3505} & \ms{0.1736}{0.0019} & \ms{0.8246}{0.0015} & \ms{0.3811}{0.0029} & \ms{0.0798}{0.0011} & \ms{0.0831}{0.0026} & \ms{0.0478}{0.0008} & \ms{0.1103}{0.0018} \\ 
& w/o $L_{spa}$ & \ms{41.8396}{1.0347} & \ms{14.8553}{0.1910} & \ms{0.1710}{0.0018} & \ms{0.7326}{0.0069} & \ms{0.3416}{0.0034} & \ms{0.0668}{0.0013} & \ms{0.0792}{0.0022} & \ms{0.0323}{0.0009} & \ms{0.0911}{0.0014} \\ 
& w/o $L_{tem}$ & \ms{41.4097}{0.8354} & \ms{14.8394}{0.2311} & \ms{0.1735}{0.0018} & \ms{0.6847}{0.0172} & \ms{0.3374}{0.0078} & \ms{0.0667}{0.0014} & \ms{0.0729}{0.0015} & \ms{0.0309}{0.0007} & \ms{0.0868}{0.0010} \\ 
& w/ GCN & \ms{40.7016}{0.5580} & \ms{14.6696}{0.3578} & \ms{0.1709}{0.0046} & \ms{0.7143}{0.0072} & \ms{0.3423}{0.0022} & \ms{0.0679}{0.0003} & \ms{0.0773}{0.0017} & \ms{0.0328}{0.0008} & \ms{0.0912}{0.0031} \\ 
& \textsc{Capri} & \textbf{\ms{39.1185}{1.0776}} & \textbf{\ms{14.3637}{0.2862}} & \textbf{\ms{0.1683}{0.0019}} & \textbf{\ms{0.6513}{0.0198}} & \textbf{\ms{0.3227}{0.0069}} & \textbf{\ms{0.0632}{0.0017}} & \textbf{\ms{0.0676}{0.0014}} & \textbf{\ms{0.0295}{0.0005}} & \textbf{\ms{0.0851}{0.0014}} \\ 
\midrule
\multirow{5}{*}{\textbf{Point}}
& w/o S.G. & \ms{48.0054}{0.5785} & \ms{13.1626}{0.1018} & \ms{0.1704}{0.0013} & \ms{0.4919}{0.0052} & \ms{0.2153}{0.0017} & \ms{0.0456}{0.0003} & \ms{0.0815}{0.0006} & \ms{0.0270}{0.0002} & \ms{0.0795}{0.0002} \\ 
& w/o $L_{spa}$ & \ms{47.3856}{0.3599} & \ms{12.9908}{0.2041} & \ms{0.1685}{0.0034} & \ms{0.4486}{0.0136} & \ms{0.1983}{0.0038} & \ms{0.0414}{0.0008} & \ms{0.0719}{0.0002} & \ms{0.0237}{0.0004} & \textbf{\ms{0.0685}{0.0007}} \\ 
& w/o $L_{tem}$ & \ms{47.1569}{0.1346} & \ms{12.9766}{0.1231} & \ms{0.1681}{0.0018} & \ms{0.4430}{0.0102} & \ms{0.1975}{0.0021} & \ms{0.0413}{0.0003} & \ms{0.0734}{0.0010} & \ms{0.0239}{0.0004} & \ms{0.0704}{0.0014} \\ 
& w/ GCN & \ms{47.8998}{0.5675} & \ms{13.1101}{0.3100} & \ms{0.1692}{0.0034} & \ms{0.4561}{0.0075} & \ms{0.1971}{0.0049} & \ms{0.0416}{0.0008} & \ms{0.0743}{0.0007} & \ms{0.0242}{0.0009} & \ms{0.0713}{0.0029} \\ 
& \textsc{Capri} & \textbf{\ms{46.7664}{0.4416}} & \textbf{\ms{12.6988}{0.1597}} & \textbf{\ms{0.1662}{0.0013}} & \textbf{\ms{0.4418}{0.0084}} & \textbf{\ms{0.1913}{0.0018}} & \textbf{\ms{0.0407}{0.0006}} & \textbf{\ms{0.0712}{0.0009}} & \textbf{\ms{0.0234}{0.0003}} & \ms{0.0696}{0.0006} \\ 
\bottomrule
\end{tabular}
}
\vskip -1em
\label{tab:ablation}
\end{table}


\subsection{Hyperparameter Study}
\label{sec:hyper}
\begin{figure}[ht]
\centering
\includegraphics[width=0.75\linewidth]{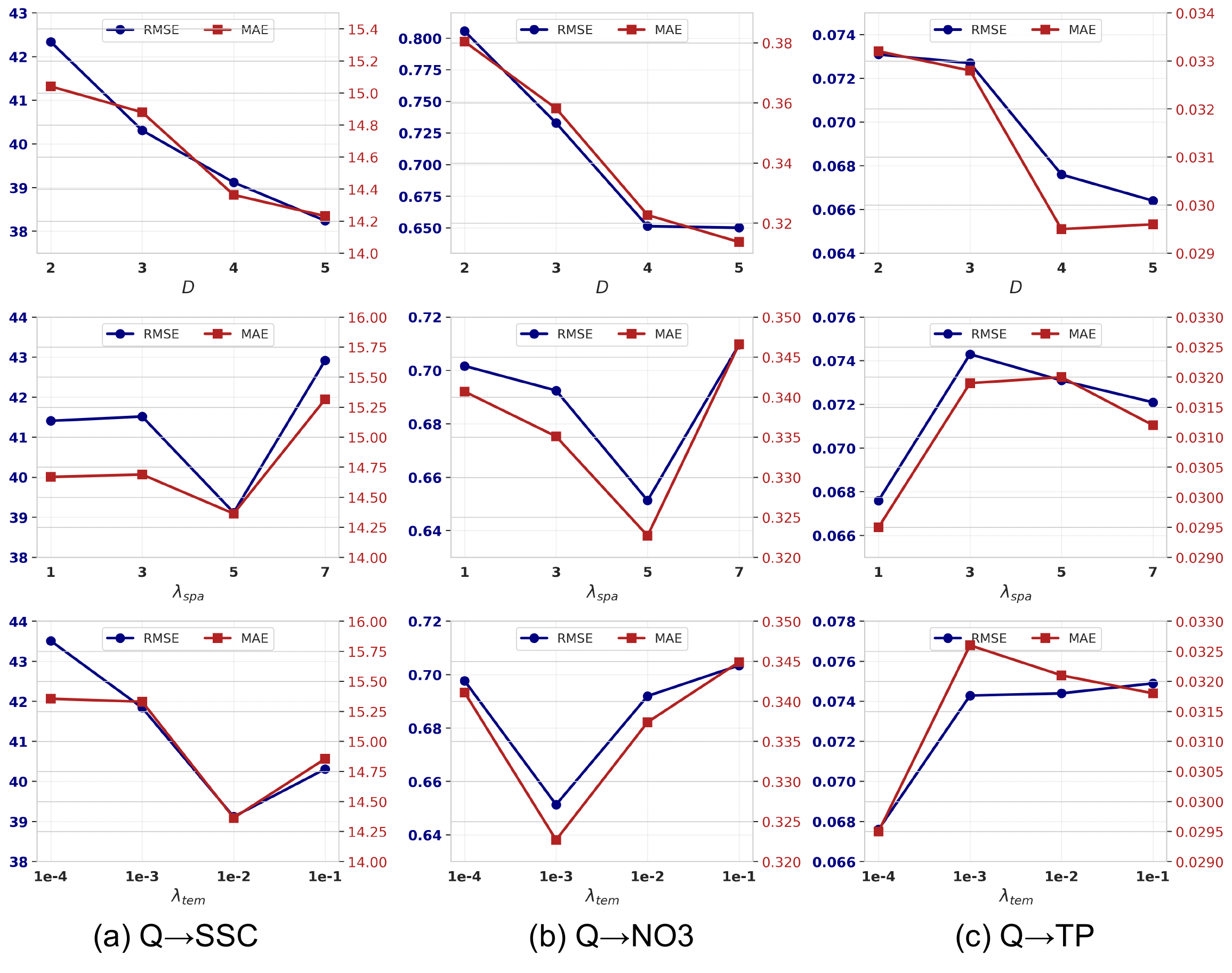} 
\vskip -1em
\caption{Hyperparameter study on three key parameters of \textsc{Capri}.}
\label{fig:hyper}
\vskip -1em
\end{figure}

We study three key parameters in \textsc{Capri}: the number of residual blocks $D$, the spatial alignment weight $\lambda_{spa}$, and the temporal alignment weight $\lambda_{tem}$ (Fig.~\ref{fig:hyper}). 
Increasing $D$ from 2 to 5 improves performance but increases complexity; we adopt $D=4$ as a trade-off, following prior work~\citep{tashiro2021csdi, liu2023pristi, yang2024frequency}. 
For $\lambda_{spa}$, a moderate value of 5 works best for SSC and NO$_3$, while Q→TP prefers a smaller value (1). For $\lambda_{tem}$, moderate values (1e-2–1e-3) perform best for SSC and NO$_3$, whereas Q→TP favors a smaller value (1e-4).
Fig.~\ref{fig:hyper} is computed on the test split and serves as a sensitivity analysis, not as a model-selection procedure: the alignment weights used in the main experiments were fixed beforehand from preliminary experiments, and all runs use the final checkpoint after 200 epochs.

A comparison of temporal alignment designs (time-domain, all-frequency, and low-frequency alignment with different cutoffs $S$) is reported in App.~\ref{sec:freq}.





\subsection{Efficiency Analysis}
\label{sec:efficiency}
\begin{figure}[H]
\centering
\includegraphics[width=0.75\linewidth]{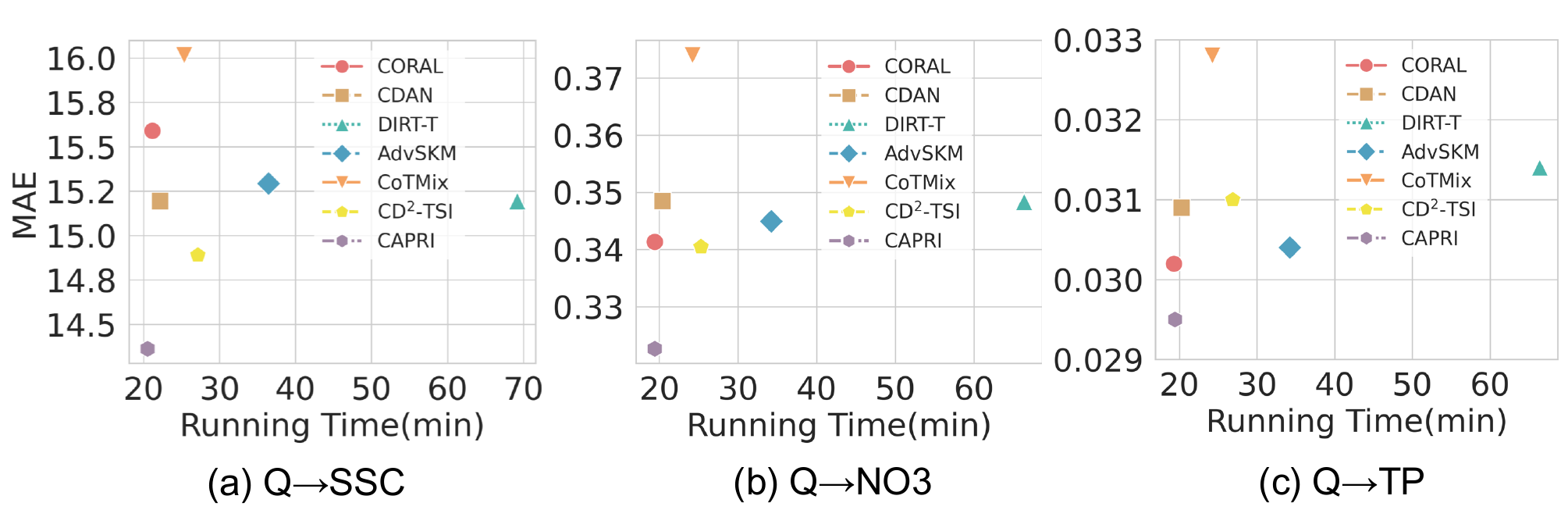} 
\vskip -1em
\caption{Efficiency comparison.}
\label{fig:time_mae}
\vskip -1em
\end{figure}

Besides effectiveness, efficiency is important for practical hydrological systems. 
We assess the training and inference cost of \textsc{Capri} on an NVIDIA RTX 4090 GPU (24 GB). Figure~\ref{fig:time_mae} shows training time versus imputation accuracy. 
\textsc{Capri} achieves high accuracy with fast training, benefiting from the shared spatial graph structure that avoids redundant computations and lightweight alignment objectives that add minimal overhead.
Parameter counts, peak GPU memory, and inference latency are reported in App.~\ref{sec:inference_cost}.
\vskip -1em

\section{Conclusion}
\label{sec:conclusion}
We studied cross-domain spatial-temporal imputation, 
where sparsely observed water quality (target domain) is reconstructed by transferring information from a related source domain measured on the same sensor network.
We introduced \textsc{Capri}, a conditional diffusion model that combines a shared graph neural network for spatially invariant dependencies with domain-specific temporal Transformers for distinct temporal dynamics. Spatial correlation alignment and frequency-domain temporal alignment are proposed to facilitate effective transfer.
\textsc{Capri} achieves the best accuracy in most of the evaluated settings, with the clearest gains under block-wise missingness, and same-backbone controls indicate that the gains require the alignment objectives rather than mere exposure to the source domain.
Limitations are discussed in App.~\ref{sec:limitations}.
Future work may explore extending \textsc{Capri} to multi-domain imputation scenarios and integrating physical constraints for scientific interpretability.

\subsubsection*{Broader Impact Statement}
This work focuses on improving the imputation of water quality data using publicly available environmental measurements and does not involve personal or sensitive information. While \textsc{Capri} may improve data usability for environmental monitoring, imputation errors can affect downstream environmental interpretation if imputed values are used without appropriate validation. Our Q→TP analysis shows that errors can concentrate around rare high-value events, which may matter most in applications involving pollution events, regulatory thresholds, or water-quality alerts. Imputed values should therefore not be treated as direct substitutes for physical measurements in high-stakes decisions; in deployment, they should not be presented as measurements, and their predictive uncertainty and provenance should be preserved.
In addition, the current evaluation is geographically limited to one watershed. Although the studied indicators represent different target domains within the shared monitoring network, behavior under substantially different hydrological, climatic, or geographic conditions remains untested. Real-world deployment should therefore be accompanied by appropriate domain expertise and validation.



\bibliography{main}
\bibliographystyle{tmlr}
\newpage
\appendix

\section{Dataset Details}
\label{sec:dataset_details}

\subsection{Hydrological Indicators}

We consider two types of indicators collected from the same monitoring stations: water quantity and water quality. 

\textbf{Water quantity (source domain).} 
We use daily discharge (Q), which measures the volumetric flow rate of water. Discharge is continuously recorded at high frequency and is typically complete, providing a dense and reliable signal.

\textbf{Water quality (target domain).} 
We consider three water quality indicators: Suspended Sediment Concentration (SSC), Nitrate (NO$_3$), and Total Phosphorus (TP). These variables reflect different physical and biogeochemical processes. 
Unlike quantity data, water quality measurements rely on laboratory analysis and manual sampling, resulting in sparse and irregular observations with significant missingness.

\subsection{Data Collection and Preprocessing}
\label{sec:data_collection}

All datasets are collected from USGS monitoring stations in the Western Lake Erie Basin (Maumee River Watershed). The data are publicly available from the USGS Water Quality Data Portal. 
The water-quality observations were downloaded with the R package \texttt{dataRetrieval} through \texttt{read\_waterdata\_daily()}, specifying the USGS monitoring-location identifier, parameter code, and start and end dates. The parameter identifiers are:
\begin{itemize}[topsep=2pt,noitemsep,leftmargin=*]
    \item NO3: USGS parameter 00631, nitrate plus nitrite, water, filtered, mg/L as nitrogen;
    \item TP: USGS parameter 00665, phosphorus, water, unfiltered, mg/L as phosphorus;
    \item SSC: USGS parameter 80154, suspended sediment concentration, mg/L.
\end{itemize}
If multiple observations were available at the same station on the same calendar day, we average them to obtain one daily value.
We perform no interpolation, forward filling, back filling, or model-based filling of SSC, NO3, or TP, and naturally unobserved days remain missing. Evaluation ground truth therefore consists of the originally reported USGS observations rather than values generated by preprocessing or a surrogate model.
Measurements from different indicators are aligned by timestamps to form multivariate time series for each domain.

\subsection{Graph Construction}

We construct a spatial graph $\mathcal{G} = (\mathcal{V}, \mathcal{E}, \mathbf{A})$ based on the monitoring network. Each node $v_i \in \mathcal{V}$ represents a retained USGS monitoring station (20 stations for Q→SSC and 12 for Q→NO3 and Q→TP; Table~\ref{tab:datasets}), and edges $\mathcal{E}$ encode hydrological connectivity between stations.

The graph is a binary directed hydrological network: a directed edge $u \rightarrow v$ is added when $v$ is the first retained downstream station of $u$ along the river network. The adjacency is binary, with no distance threshold or distance-based weighting, and geographic proximity is not used as an additional edge source. Directionality is handled by the forward and backward diffusion supports of DGC with $K=2$ propagation hops (Sec.~\ref{sec:denoising_network}). The adjacency matrix $\mathbf{A} \in \mathbb{R}^{N \times N}$ is shared across domains, allowing information to propagate along upstream–downstream relationships. 

This shared topology captures domain-invariant spatial dependencies and serves as the basis for cross-domain knowledge transfer.

\subsection{Temporal Split and Windowing}
\label{sec:split}
Table~\ref{tab:split} summarizes the split and windowing protocol. Training and validation windows may overlap within their own split because the stride is 1, but this overlap never crosses split boundaries. For the test set, the final partial window may reuse several earlier timestamps; these already-evaluated positions are removed so that no entry is scored twice.
Normalization statistics are not fitted on the training split only: following the preprocessing convention of CSDI~\citep{tashiro2021csdi}, one mean and standard deviation per station is computed from the observed values of the full series before splitting. The same preprocessing is applied to \textsc{Capri} and all compared methods.

\begin{table}[H]
\centering
\caption{Chronological split and windowing protocol (identical for the three datasets).}
\label{tab:split}
\small
\begin{tabular}{ll}
\toprule
\textbf{Item} & \textbf{Value} \\
\midrule
Split rule & chronological, on the raw time axis, before windowing \\
Training & days $[0, 1908)$ \\ 
Validation & days $[1908, 2180)$ \\ 
Test & days $[2180, 2726)$ \\ 
Window length $L$ & 16 \\
Stride (training / validation) & 1 \\
Stride (test) & 16 \\
Window overlap across splits & none \\
Timestamps shared across splits & none \\
\bottomrule
\end{tabular}
\end{table}

\subsection{Block-Missing Evaluation Protocol}
\label{sec:mask_pseudocode}
Algorithm~\ref{alg:block_mask} gives the block-missing evaluation masking procedure, which follows the masking strategy of PriSTI~\citep{liu2023pristi}. The mask is generated on the full temporal series before window extraction. We use block-start probability $p=0.0015$ (the ``0.15\%'' in Sec.~\ref{sec:experiment}), random point-mask probability $p_{rand}=0.05$, and $L=16$, so each station uses a block length sampled uniformly from 8 to 31 timestamps.

\begin{algorithm}[H]
\caption{Block-missing evaluation mask}
\label{alg:block_mask}
\footnotesize
\begin{algorithmic}[1]
\Require Observation mask $\mathbf{M} \in \{0,1\}^{T \times N}$ (1 = observed), sequence length $L$, block-start probability $p$, random point-mask probability $p_{rand}$
\Ensure Conditional mask and evaluation target mask
\State Initialize the artificial missing mask $\mathbf{B} \gets \mathbf{0}$
\State \textit{// Step 1: block missingness}
\For{each timestamp $t$ and station $n$}
    \State Mark $(t, n)$ as a block start with probability $p$
\EndFor
\For{each station $n$ with at least one block start}
    \State Sample one block length $l_n$ uniformly from $\{L/2, \dots, 2L-1\}$
    \For{each block start $t$ at station $n$}
        \State Set $\mathbf{B}[t{:}t+l_n, n] \gets 1$, clipping the interval at $T$
    \EndFor
\EndFor
\State \textit{// Step 2: random point missingness}
\For{each timestamp $t$ and station $n$}
    \State Set $\mathbf{B}[t, n] \gets 1$ with probability $p_{rand}$
\EndFor
\State \textit{// Step 3: model inputs and evaluation targets}
\State $\mathbf{M}^{eval} \gets \mathbf{B} \wedge \mathbf{M}$, \quad $\mathbf{M}^{co} \gets \mathbf{M} \wedge \neg \mathbf{B}$
\State \Return $\mathbf{M}^{co}$, $\mathbf{M}^{eval}$
\end{algorithmic}
\end{algorithm}

\section{Visualization of Probabilistic Imputation}
\begin{figure}[H]
\centering
\includegraphics[width=0.85\linewidth]{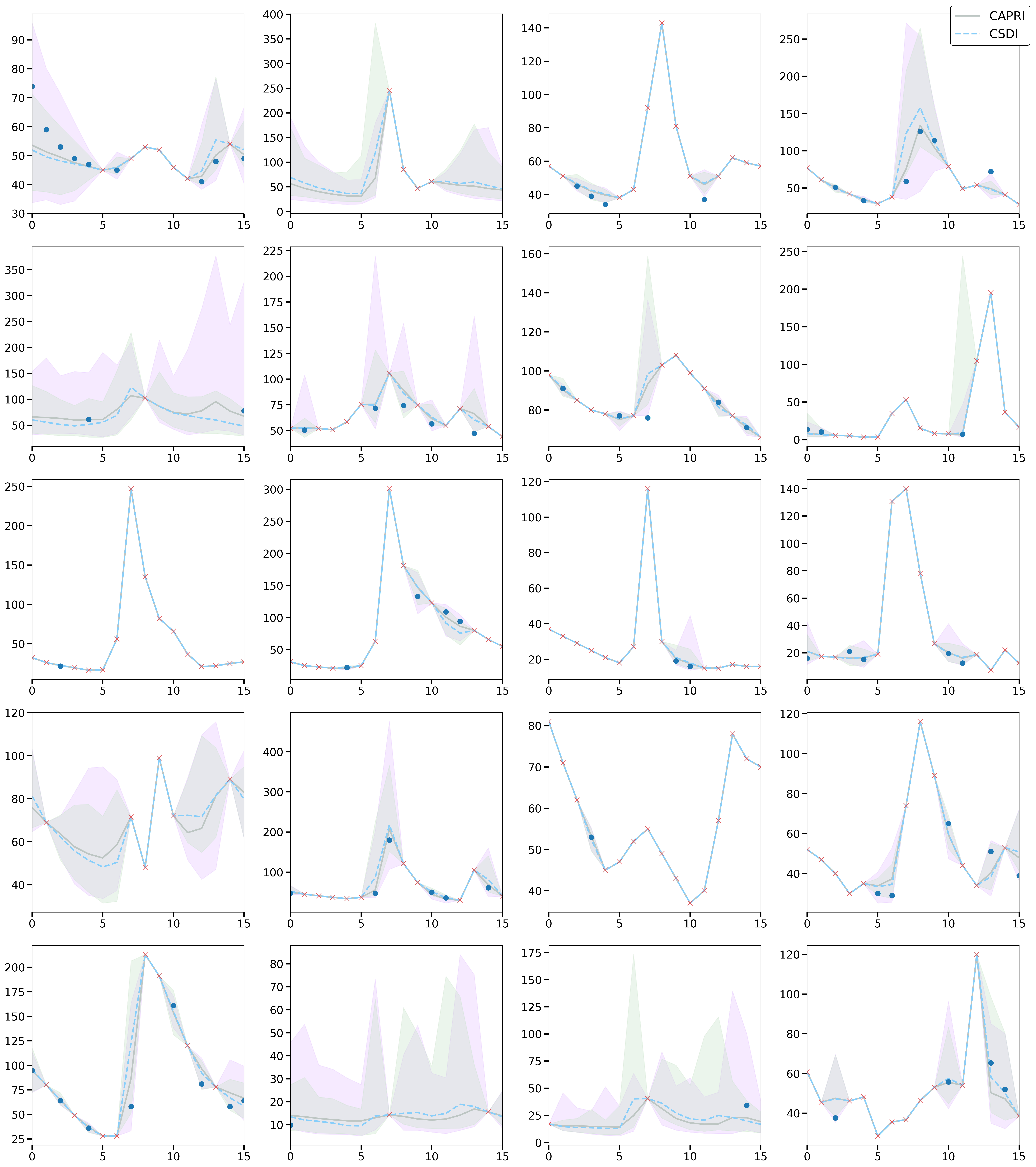} 
\caption{Imputation examples on the Q→SSC dataset. The horizontal axis represents time, and the vertical axis represents value.}
\label{fig:visualization}
\vskip -1em
\end{figure}

Figure~\ref{fig:visualization} shows results in the Q→SSC dataset, where red crosses denote observations, blue circles are missing ground truths, solid and dashed lines indicate median imputations from \textsc{Capri} and CSDI, and shaded areas mark their 5th–95th percentiles (purple for \textsc{Capri}, green for CSDI). 
\textsc{Capri}’s predicted distribution not only covers the observed data more effectively, reflecting a better capture of uncertainty, but its median imputations also align more closely with the missing ground truths, demonstrating higher accuracy in reconstructing missing values.


\section{Additional Experimental Results}
\label{sec:additional_results}

\subsection{Implementation of the Transfer Baselines}
\label{sec:impl_details}
For the adapted transfer baselines (CORAL, CDAN, DIRT-T, AdvSKM, and CoTMix), ``same backbone'' means the same diffusion schedule and number of steps, $D=4$ residual blocks with $C=64$ hidden channels, diffusion-step and side-information embeddings, 2-hop DGC spatial module, one-layer 8-head temporal Transformer, optimizer, training schedule, batch size, masking protocol, chronological split, and evaluation procedure. Source and target networks are trained jointly with the same noise-prediction objective; only $\mathcal{L}_{spa}$ and $\mathcal{L}_{tem}$ are replaced by the baseline-specific adaptation objective, which is mostly applied to the aggregated hidden representation before the output projector, while method-specific components are retained where the original formulation requires them (e.g., the input-level temporal mixing of CoTMix and the adversarial components of CDAN and DIRT-T).

\subsection{Source-Utilization Variants}
\label{sec:source_util}
Table~\ref{tab:info_settings} lists the information available to each source-utilization variant during training and inference, and Table~\ref{tab:source_util} reports their results. All variants use the same backbone, chronological split, masking protocol, optimizer, training budget, diffusion configuration, and evaluation masks as \textsc{Capri}.
None of the variants matches \textsc{Capri} under block missingness, including the two that keep Q available at inference. Under point missingness, \textsc{Capri} is best on Q→SSC and Q→NO3, while station concatenation, which uses Q at inference, is slightly better on Q→TP. Conditioning on Q during training and removing it at inference degrades performance markedly, showing that a model that conditions directly on Q develops an inference-time dependence on that input.

\begin{table}[H]
\centering
\caption{Information settings of the source-utilization variants.}
\label{tab:info_settings}
\small
\begin{tabular}{llll}
\toprule
\textbf{Method} & \textbf{Q at training} & \textbf{Q at inference} & \textbf{Setting} \\
\midrule
Channel concatenation & available & available & source-available inference \\
Station concatenation & available & available & source-available inference \\
Condition on source & available & set to zero & source-removal diagnostic \\
\textsc{Capri} & via source branch and alignment & not required & source-free inference \\
\bottomrule
\end{tabular}
\end{table}

\begin{table}[H]
\centering
\caption{Source-utilization variants (mean $\pm$ std over 5 runs). Bold marks the best result in each column within each dataset.}
\label{tab:source_util}
\setlength{\tabcolsep}{3pt}
\resizebox{\textwidth}{!}{
\begin{tabular}{lcccccc}
\toprule
\multirow{2}{*}{\textbf{Method}} & \multicolumn{3}{c}{\textbf{Block}} & \multicolumn{3}{c}{\textbf{Point}} \\
\cmidrule(lr){2-4} \cmidrule(lr){5-7}
& \textbf{RMSE} & \textbf{MAE} & \textbf{CRPS} & \textbf{RMSE} & \textbf{MAE} & \textbf{CRPS} \\
\midrule
\multicolumn{7}{l}{\textit{Q→SSC}} \\
\textsc{Capri} & \textbf{\ms{39.1185}{1.0776}} & \textbf{\ms{14.3637}{0.2862}} & \textbf{\ms{0.1683}{0.0019}} & \textbf{\ms{46.7664}{0.4416}} & \textbf{\ms{12.6988}{0.1597}} & \textbf{\ms{0.1662}{0.0013}} \\ 
Channel concatenation & \ms{43.1951}{1.7528} & \ms{15.4699}{0.2294} & \ms{0.1753}{0.0045} & \ms{48.4371}{0.5641} & \ms{14.1949}{0.1830} & \ms{0.1741}{0.0026} \\ 
Station concatenation & \ms{42.5379}{1.8714} & \ms{15.1693}{0.3734} & \ms{0.1729}{0.0048} & \ms{47.1528}{0.4523} & \ms{13.9988}{0.1735} & \ms{0.1739}{0.0020} \\ 
Condition on source & \ms{62.4829}{1.8396} & \ms{22.8943}{0.4248} & \ms{0.2941}{0.0082} & \ms{60.4916}{0.5841} & \ms{18.4067}{0.3082} & \ms{0.2525}{0.0055} \\ 
\midrule
\multicolumn{7}{l}{\textit{Q→NO3}} \\
\textsc{Capri} & \textbf{\ms{0.6513}{0.0198}} & \textbf{\ms{0.3227}{0.0069}} & \textbf{\ms{0.0632}{0.0017}} & \textbf{\ms{0.4418}{0.0084}} & \textbf{\ms{0.1913}{0.0018}} & \textbf{\ms{0.0407}{0.0006}} \\ 
Channel concatenation & \ms{0.7089}{0.0189} & \ms{0.3486}{0.0105} & \ms{0.0701}{0.0013} & \ms{0.4553}{0.0112} & \ms{0.1982}{0.0034} & \ms{0.0415}{0.0007} \\ 
Station concatenation & \ms{0.7123}{0.0096} & \ms{0.3556}{0.0052} & \ms{0.0711}{0.0013} & \ms{0.4501}{0.0126} & \ms{0.1946}{0.0031} & \ms{0.0413}{0.0006} \\ 
Condition on source & \ms{0.7384}{0.0222} & \ms{0.3778}{0.0030} & \ms{0.0777}{0.0010} & \ms{0.4919}{0.0112} & \ms{0.2261}{0.0039} & \ms{0.0479}{0.0008} \\ 
\midrule
\multicolumn{7}{l}{\textit{Q→TP}} \\
\textsc{Capri} & \textbf{\ms{0.0676}{0.0014}} & \textbf{\ms{0.0295}{0.0005}} & \textbf{\ms{0.0851}{0.0014}} & \ms{0.0712}{0.0009} & \ms{0.0234}{0.0003} & \ms{0.0696}{0.0006} \\ 
Channel concatenation & \ms{0.0736}{0.0074} & \ms{0.0302}{0.0012} & \ms{0.0920}{0.0030} & \ms{0.0715}{0.0006} & \ms{0.0236}{0.0003} & \ms{0.0714}{0.0011} \\ 
Station concatenation & \ms{0.0741}{0.0007} & \ms{0.0315}{0.0003} & \ms{0.0905}{0.0020} & \textbf{\ms{0.0708}{0.0004}} & \textbf{\ms{0.0229}{0.0002}} & \textbf{\ms{0.0691}{0.0006}} \\ 
Condition on source & \ms{0.1068}{0.0027} & \ms{0.0480}{0.0008} & \ms{0.1420}{0.0015} & \ms{0.0855}{0.0018} & \ms{0.0291}{0.0003} & \ms{0.0888}{0.0009} \\ 
\bottomrule
\end{tabular}
}
\end{table}

\subsection{Improvements over the Strongest Baselines and Significance Tests}
\label{sec:significance}
Tables~\ref{tab:sig_rmse} and~\ref{tab:sig_mae} compare \textsc{Capri} with the strongest baseline of each setting in Table~\ref{tab:overall}. The $p$-values come from two-sided paired $t$-tests over the five matched runs, where each pair shares the training seed, chronological split, normalization statistics, evaluation mask, number of samples (100), and metric implementation. Before correction for multiple comparisons, \textsc{Capri} is better at $p<0.05$ in five of the six settings for both RMSE and MAE; in the remaining setting (Q→TP point), the RMSE difference is not significant ($p=0.061$) and the baseline is better in MAE ($p=0.021$). After Holm correction across the six comparisons of each metric, only the Q→SSC block RMSE improvement remains significant at the 0.05 level. The $p$-values in the tables are not adjusted.

\begin{table}[H]
\centering
\caption{RMSE of \textsc{Capri} vs.\ the strongest baseline in each setting. Relative improvement is positive when \textsc{Capri} is better; $p$-values are unadjusted.}
\label{tab:sig_rmse}
\small
\begin{tabular}{llcccc}
\toprule
\textbf{Setting} & \textbf{Strongest baseline} & \textbf{Baseline} & \textsc{Capri} & \textbf{Rel.\ improvement} & \textbf{$p$-value} \\
\midrule
Q→SSC Block & CD$^2$-TSI & 42.9831 & 39.1185 & +8.99\% & 0.006 \\ 
Q→SSC Point & CD$^2$-TSI & 47.3513 & 46.7664 & +1.24\% & 0.034 \\ 
Q→NO3 Block & CD$^2$-TSI & 0.6833 & 0.6513 & +4.68\% & 0.014 \\ 
Q→NO3 Point & DIRT-T & 0.4468 & 0.4418 & +1.12\% & 0.017 \\ 
Q→TP Block & FGTI & 0.0693 & 0.0676 & +2.45\% & 0.037 \\ 
Q→TP Point & AdvSKM & 0.0699 & 0.0712 & $-$1.86\% & 0.061 \\ 
\midrule
\multicolumn{4}{l}{Macro average over six settings} & +2.77\% & \\ 
\bottomrule
\end{tabular}
\end{table}

\begin{table}[H]
\centering
\caption{MAE of \textsc{Capri} vs.\ the strongest baseline in each setting. Relative improvement is positive when \textsc{Capri} is better; $p$-values are unadjusted.}
\label{tab:sig_mae}
\small
\begin{tabular}{llcccc}
\toprule
\textbf{Setting} & \textbf{Strongest baseline} & \textbf{Baseline} & \textsc{Capri} & \textbf{Rel.\ improvement} & \textbf{$p$-value} \\
\midrule
Q→SSC Block & CD$^2$-TSI & 14.8902 & 14.3637 & +3.54\% & 0.018 \\ 
Q→SSC Point & CORAL & 12.9554 & 12.6988 & +1.98\% & 0.043 \\ 
Q→NO3 Block & CD$^2$-TSI & 0.3405 & 0.3227 & +5.23\% & 0.009 \\ 
Q→NO3 Point & DIRT-T & 0.1941 & 0.1913 & +1.44\% & 0.012 \\ 
Q→TP Block & FGTI & 0.0300 & 0.0295 & +1.67\% & 0.049 \\ 
Q→TP Point & AdvSKM / CSDI & 0.0225 & 0.0234 & $-$4.00\% & 0.021 \\ 
\midrule
\multicolumn{4}{l}{Macro average over six settings} & +1.64\% & \\ 
\bottomrule
\end{tabular}
\end{table}

\subsection{Magnitude-Stratified Error Analysis on Q→TP}
\label{sec:tp_analysis}
For the Q→TP point-wise setting, we sort the ground-truth TP values at the evaluated positions of each station and divide them into four station-specific magnitude quartiles, then compute RMSE within each quartile. We also report the fraction of the total squared error contributed by the highest 10\% of target values and the coverage of the 90\% predictive interval (Table~\ref{tab:tp_quartile}). For all three methods, the error is concentrated in the highest-value quartile. For \textsc{Capri}, the highest 10\% of TP targets account for 78.5\% of the total squared error, and the RMSE within the highest station-wise magnitude quartile (0.1319) is several times larger than within the lower three quartiles (0.0236--0.0369).
Spatial-correlation and low-frequency temporal alignment are most useful when target behavior is captured by spatial dependencies and shared global trends; their benefit is limited when the error is dominated by sparse, high-amplitude events that these shared structures do not represent. We discuss this limitation in App.~\ref{sec:limitations}.

\begin{table}[H]
\centering
\caption{Magnitude-stratified RMSE on Q→TP under point missingness. ``SE share'' is the fraction of the total squared error contributed by the highest 10\% of target values.}
\label{tab:tp_quartile}
\small
\setlength{\tabcolsep}{4pt}
\resizebox{\textwidth}{!}{
\begin{tabular}{lccccccc}
\toprule
\textbf{Method} & \textbf{Overall RMSE} & \textbf{Lowest 25\%} & \textbf{Second 25\%} & \textbf{Third 25\%} & \textbf{Highest 25\%} & \textbf{SE share} & \textbf{90\% coverage} \\
\midrule
\textsc{Capri} & \ms{0.0712}{0.0009} & 0.0284 & 0.0236 & 0.0369 & 0.1319 & 78.5\% & 81.7\% \\ 
Target-only & \ms{0.0722}{0.0007} & 0.0300 & 0.0244 & 0.0385 & 0.1348 & 77.8\% & 80.6\% \\ 
CSDI & \ms{0.0704}{0.0006} & 0.0265 & 0.0213 & 0.0350 & 0.1286 & 79.2\% & 82.1\% \\ 
\bottomrule
\end{tabular}
}
\end{table}

\subsection{CRPS of Probabilistic Methods}
\label{sec:crps}
CRPS requires a predictive distribution and is therefore not applicable to the deterministic baselines in Table~\ref{tab:overall}. Table~\ref{tab:crps} reports CRPS for the probabilistic imputation methods.

\begin{table}[H]
\centering
\caption{CRPS of probabilistic imputation methods (mean $\pm$ std over 5 runs). Bold marks the best result in each column.}
\label{tab:crps}
\setlength{\tabcolsep}{3pt}
\resizebox{\textwidth}{!}{
\begin{tabular}{lcccccc}
\toprule
\multirow{2}{*}{\textbf{Method}} & \multicolumn{2}{c}{\textbf{Q→SSC}} & \multicolumn{2}{c}{\textbf{Q→NO3}} & \multicolumn{2}{c}{\textbf{Q→TP}} \\
\cmidrule(lr){2-3} \cmidrule(lr){4-5} \cmidrule(lr){6-7}
& \textbf{Block} & \textbf{Point} & \textbf{Block} & \textbf{Point} & \textbf{Block} & \textbf{Point} \\
\midrule
CSDI & \ms{0.1745}{0.0017} & \ms{0.1684}{0.0020} & \ms{0.0681}{0.0021} & \ms{0.0410}{0.0003} & \ms{0.0868}{0.0022} & \ms{0.0662}{0.0010} \\ 
PriSTI & \ms{0.2019}{0.0072} & \ms{0.1856}{0.0029} & \ms{0.0703}{0.0018} & \ms{0.0422}{0.0003} & \ms{0.0946}{0.0007} & \ms{0.0701}{0.0004} \\ 
FGTI & \ms{0.2141}{0.0050} & \ms{0.1932}{0.0070} & \ms{0.0759}{0.0033} & \ms{0.0416}{0.0006} & \ms{0.0923}{0.0040} & \ms{0.0995}{0.0638} \\ 
CD$^2$-TSI & \ms{0.1745}{0.0049} & \ms{0.1672}{0.0015} & \ms{0.0675}{0.0016} & \ms{0.0413}{0.0006} & \ms{0.0859}{0.0019} & \textbf{\ms{0.0656}{0.0007}} \\ 
\textsc{Capri} & \textbf{\ms{0.1683}{0.0019}} & \textbf{\ms{0.1662}{0.0013}} & \textbf{\ms{0.0632}{0.0017}} & \textbf{\ms{0.0407}{0.0006}} & \textbf{\ms{0.0851}{0.0014}} & \ms{0.0696}{0.0006} \\ 
\bottomrule
\end{tabular}
}
\end{table}

\subsection{Extreme Missingness}
\label{sec:high_missing}
Table~\ref{tab:high_missing} extends the missing-rate analysis of Sec.~\ref{sec:experiment} from 10--50\% to 70\%, 80\%, and 90\% missingness.

\begin{table}[H]
\centering
\caption{Results under 70--90\% missingness (mean $\pm$ std over 5 runs). Bold marks the best result in each column within each dataset.}
\label{tab:high_missing}
\setlength{\tabcolsep}{2pt}
\resizebox{\textwidth}{!}{
\begin{tabular}{lccccccccc}
\toprule
\multirow{2}{*}{\textbf{Method}} & \multicolumn{3}{c}{\textbf{70\%}} & \multicolumn{3}{c}{\textbf{80\%}} & \multicolumn{3}{c}{\textbf{90\%}} \\
\cmidrule(lr){2-4} \cmidrule(lr){5-7} \cmidrule(lr){8-10}
& \textbf{RMSE} & \textbf{MAE} & \textbf{CRPS} & \textbf{RMSE} & \textbf{MAE} & \textbf{CRPS} & \textbf{RMSE} & \textbf{MAE} & \textbf{CRPS} \\
\midrule
\multicolumn{10}{l}{\textit{Q→SSC}} \\
CSDI & \ms{59.6494}{0.8106} & \ms{19.3284}{0.1188} & \ms{0.2400}{0.0011} & \ms{60.7746}{0.5954} & \ms{21.0864}{0.1292} & \ms{0.2669}{0.0008} & \ms{64.5127}{0.6506} & \ms{24.6480}{0.1578} & \ms{0.3111}{0.0022} \\ 
PriSTI & \ms{59.3882}{0.5726} & \ms{19.8365}{0.1217} & \ms{0.2496}{0.0028} & \ms{61.2011}{1.0222} & \ms{21.9598}{0.1465} & \ms{0.2801}{0.0030} & \ms{67.7340}{1.0336} & \ms{25.8138}{0.0112} & \ms{0.3283}{0.0026} \\ 
CD$^2$-TSI & \ms{58.9760}{0.3322} & \ms{19.0974}{0.1130} & \ms{0.2378}{0.0020} & \ms{60.4517}{0.3640} & \ms{20.9835}{0.1180} & \ms{0.2662}{0.0018} & \ms{64.6041}{0.1188} & \ms{24.5578}{0.1515} & \ms{0.3111}{0.0010} \\ 
\textsc{Capri} & \textbf{\ms{57.1005}{0.2343}} & \textbf{\ms{18.9869}{0.1285}} & \textbf{\ms{0.2341}{0.0007}} & \textbf{\ms{58.5132}{0.5842}} & \textbf{\ms{19.5991}{0.1245}} & \textbf{\ms{0.2594}{0.0019}} & \textbf{\ms{62.6405}{0.6516}} & \textbf{\ms{23.3928}{0.1400}} & \textbf{\ms{0.3042}{0.0018}} \\ 
\midrule
\multicolumn{10}{l}{\textit{Q→NO3}} \\
CSDI & \ms{0.8256}{0.0079} & \ms{0.4187}{0.0024} & \ms{0.0879}{0.0002} & \ms{1.1476}{0.0189} & \ms{0.5636}{0.0041} & \ms{0.1185}{0.0007} & \ms{1.4956}{0.0209} & \ms{0.8008}{0.0055} & \ms{0.1653}{0.0007} \\ 
PriSTI & \ms{0.7902}{0.0071} & \ms{0.4083}{0.0038} & \ms{0.0867}{0.0005} & \ms{1.1282}{0.0082} & \ms{0.5613}{0.0021} & \ms{0.1191}{0.0006} & \ms{1.4437}{0.0142} & \ms{0.7782}{0.0047} & \ms{0.1615}{0.0009} \\ 
CD$^2$-TSI & \ms{0.8254}{0.0025} & \ms{0.4156}{0.0039} & \ms{0.0874}{0.0007} & \ms{1.1359}{0.0091} & \ms{0.5609}{0.0093} & \ms{0.1174}{0.0012} & \ms{1.4679}{0.0283} & \ms{0.7906}{0.0129} & \ms{0.1628}{0.0019} \\ 
\textsc{Capri} & \textbf{\ms{0.7880}{0.0058}} & \textbf{\ms{0.4036}{0.0015}} & \textbf{\ms{0.0846}{0.0000}} & \textbf{\ms{1.1131}{0.0104}} & \textbf{\ms{0.5438}{0.0047}} & \textbf{\ms{0.1076}{0.0005}} & \textbf{\ms{1.4259}{0.0111}} & \textbf{\ms{0.7629}{0.0048}} & \textbf{\ms{0.1605}{0.0010}} \\ 
\midrule
\multicolumn{10}{l}{\textit{Q→TP}} \\
CSDI & \ms{0.2377}{0.0015} & \ms{0.0461}{0.0003} & \ms{0.1342}{0.0006} & \ms{0.2229}{0.0016} & \ms{0.0522}{0.0001} & \ms{0.1512}{0.0001} & \ms{0.2752}{0.0002} & \ms{0.0686}{0.0004} & \ms{0.1997}{0.0009} \\ 
PriSTI & \ms{0.2342}{0.0047} & \ms{0.0457}{0.0003} & \ms{0.1341}{0.0011} & \ms{0.2378}{0.0070} & \ms{0.0539}{0.0005} & \ms{0.1562}{0.0018} & \ms{0.2773}{0.0007} & \ms{0.0698}{0.0005} & \ms{0.2028}{0.0020} \\ 
CD$^2$-TSI & \ms{0.2321}{0.0095} & \ms{0.0459}{0.0004} & \ms{0.1337}{0.0013} & \textbf{\ms{0.2192}{0.0094}} & \textbf{\ms{0.0521}{0.0003}} & \textbf{\ms{0.1506}{0.0013}} & \ms{0.2752}{0.0005} & \ms{0.0688}{0.0004} & \ms{0.2000}{0.0008} \\ 
\textsc{Capri} & \textbf{\ms{0.2243}{0.0046}} & \textbf{\ms{0.0415}{0.0005}} & \textbf{\ms{0.1263}{0.0016}} & \ms{0.2281}{0.0091} & \ms{0.0523}{0.0005} & \ms{0.1507}{0.0016} & \textbf{\ms{0.2738}{0.0000}} & \textbf{\ms{0.0631}{0.0003}} & \textbf{\ms{0.1944}{0.0006}} \\ 
\bottomrule
\end{tabular}
}
\end{table}

\subsection{Same-Backbone Controls and Spatial Alignment Forms}
\label{sec:controls}
Because the single-domain baselines in Table~\ref{tab:overall} use different architectures, we first test whether the gains come from cross-domain transfer rather than from the backbone itself (Table~\ref{tab:controls}(a); MAE and CRPS in App.~\ref{sec:controls_full}). All controls use the same denoising backbone, diffusion configuration, optimization schedule, masking protocol, and training budget as \textsc{Capri}.
\textbf{Target-only} trains the target denoising network without the source domain or alignment objectives.
\textbf{Target + Source, no sharing, no alignment} trains source and target jointly with domain-specific graph modules and without $\mathcal{L}_{spa}$ and $\mathcal{L}_{tem}$.
\textbf{Target + Source, shared graph, no alignment} shares the spatial graph module and keeps domain-specific temporal modules, without $\mathcal{L}_{spa}$ and $\mathcal{L}_{tem}$.
\textbf{+ $\mathcal{L}_{tem}$ only} and \textbf{+ $\mathcal{L}_{spa}$ only} add one alignment term to the shared-graph model; they are the w/o $L_{spa}$ and w/o $L_{tem}$ variants of Table~\ref{tab:ablation}.
\textbf{Shared temporal Transformer} additionally shares the temporal Transformer parameters across domains instead of using domain-specific temporal modules.
Three observations follow. First, adding the source domain without alignment does not reproduce the gains of \textsc{Capri}: both no-alignment variants stay close to target-only training, better in some settings and worse in others. Second, each alignment term alone improves over the shared-graph no-alignment variant in most but not all settings, while combining both gives the lowest RMSE in all six settings. Third, sharing the temporal Transformer is worse than \textsc{Capri} in every setting, supporting domain-specific temporal modeling for indicators with different temporal dynamics.

Table~\ref{tab:controls}(b) compares the normalized station-correlation alignment of Eq.~\ref{eq:corr} with an unnormalized Gram-matrix alignment (without centering and standardization) and a direct MSE between source and target hidden features. The normalized correlation performs best in all six settings. Raw-feature matching is the weakest, suggesting that transferring the relative spatial dependency structure is more effective than forcing source and target representations to match directly, and removing centering and standardization consistently degrades performance.

\begin{table}[H]
\centering
\caption{Same-backbone controls and spatial alignment forms (RMSE, mean $\pm$ std over 5 runs). Bold marks the best result in each column within each panel.}
\label{tab:controls}
\setlength{\tabcolsep}{3pt}
\resizebox{\textwidth}{!}{
\begin{tabular}{lcccccc}
\toprule
\multirow{2}{*}{\textbf{Variant}} & \multicolumn{2}{c}{\textbf{Q→SSC}} & \multicolumn{2}{c}{\textbf{Q→NO3}} & \multicolumn{2}{c}{\textbf{Q→TP}} \\
\cmidrule(lr){2-3} \cmidrule(lr){4-5} \cmidrule(lr){6-7}
& \textbf{Block} & \textbf{Point} & \textbf{Block} & \textbf{Point} & \textbf{Block} & \textbf{Point} \\
\midrule
\multicolumn{7}{l}{\textit{(a) Same-backbone controls}} \\
Target-only & \ms{42.6328}{0.9750} & \ms{48.7335}{0.1363} & \ms{0.7097}{0.0197} & \ms{0.4596}{0.0109} & \ms{0.0761}{0.0021} & \ms{0.0722}{0.0007} \\ 
Target + Source, no sharing, no alignment & \ms{43.4399}{1.4942} & \ms{49.8232}{0.7892} & \ms{0.6889}{0.0202} & \ms{0.4624}{0.0073} & \ms{0.0766}{0.0047} & \ms{0.0731}{0.0003} \\ 
Target + Source, shared graph, no alignment & \ms{42.0897}{1.5318} & \ms{49.1146}{1.1245} & \ms{0.6903}{0.0192} & \ms{0.4575}{0.0061} & \ms{0.0740}{0.0049} & \ms{0.0730}{0.0002} \\ 
+ $\mathcal{L}_{tem}$ only (= w/o $L_{spa}$) & \ms{41.8396}{1.0347} & \ms{47.3856}{0.3599} & \ms{0.7326}{0.0069} & \ms{0.4486}{0.0136} & \ms{0.0792}{0.0022} & \ms{0.0719}{0.0002} \\ 
+ $\mathcal{L}_{spa}$ only (= w/o $L_{tem}$) & \ms{41.4097}{0.8354} & \ms{47.1569}{0.1346} & \ms{0.6847}{0.0172} & \ms{0.4430}{0.0102} & \ms{0.0729}{0.0015} & \ms{0.0734}{0.0010} \\ 
Shared temporal Transformer & \ms{42.0737}{1.9332} & \ms{50.3846}{2.7391} & \ms{0.7193}{0.0328} & \ms{0.4712}{0.0111} & \ms{0.0729}{0.0035} & \ms{0.0745}{0.0020} \\ 
\textsc{Capri} (full) & \textbf{\ms{39.1185}{1.0776}} & \textbf{\ms{46.7664}{0.4416}} & \textbf{\ms{0.6513}{0.0198}} & \textbf{\ms{0.4418}{0.0084}} & \textbf{\ms{0.0676}{0.0014}} & \textbf{\ms{0.0712}{0.0009}} \\ 
\midrule
\multicolumn{7}{l}{\textit{(b) Spatial alignment form}} \\
Normalized correlation (\textsc{Capri}) & \textbf{\ms{39.1185}{1.0776}} & \textbf{\ms{46.7664}{0.4416}} & \textbf{\ms{0.6513}{0.0198}} & \textbf{\ms{0.4418}{0.0084}} & \textbf{\ms{0.0676}{0.0014}} & \textbf{\ms{0.0712}{0.0009}} \\ 
Unnormalized Gram matrix & \ms{42.4843}{0.4633} & \ms{49.0280}{0.2113} & \ms{0.7085}{0.0291} & \ms{0.4674}{0.0046} & \ms{0.0729}{0.0017} & \ms{0.0725}{0.0018} \\ 
Raw-feature MSE & \ms{46.0875}{0.5258} & \ms{52.1147}{0.4247} & \ms{0.8048}{0.0087} & \ms{0.5401}{0.0109} & \ms{0.0741}{0.0040} & \ms{0.0749}{0.0001} \\ 
\bottomrule
\end{tabular}
}
\end{table}

\subsection{Same-Backbone Controls: All Metrics}
\label{sec:controls_full}
Table~\ref{tab:controls_full} reports RMSE, MAE, and CRPS for the target-only control and the source--target control without graph sharing or alignment; the single-alignment variants are reported in Table~\ref{tab:ablation} (w/o $L_{spa}$ and w/o $L_{tem}$).

\begin{table}[H]
\centering
\caption{Same-backbone controls with all metrics (mean $\pm$ std over 5 runs). Bold marks the best result in each column within each dataset.}
\label{tab:controls_full}
\setlength{\tabcolsep}{3pt}
\resizebox{\textwidth}{!}{
\begin{tabular}{lcccccc}
\toprule
\multirow{2}{*}{\textbf{Variant}} & \multicolumn{3}{c}{\textbf{Block}} & \multicolumn{3}{c}{\textbf{Point}} \\
\cmidrule(lr){2-4} \cmidrule(lr){5-7}
& \textbf{RMSE} & \textbf{MAE} & \textbf{CRPS} & \textbf{RMSE} & \textbf{MAE} & \textbf{CRPS} \\
\midrule
\multicolumn{7}{l}{\textit{Q→SSC}} \\
Target-only & \ms{42.6328}{0.9750} & \ms{15.3712}{0.3153} & \ms{0.1762}{0.0074} & \ms{48.7335}{0.1363} & \ms{13.1491}{0.0805} & \ms{0.1712}{0.0020} \\ 
Target + Source, no sharing, no alignment & \ms{43.4399}{1.4942} & \ms{15.1313}{0.2741} & \ms{0.1758}{0.0047} & \ms{49.8232}{0.7892} & \ms{13.3807}{0.0777} & \ms{0.1740}{0.0014} \\ 
\textsc{Capri} (full) & \textbf{\ms{39.1185}{1.0776}} & \textbf{\ms{14.3637}{0.2862}} & \textbf{\ms{0.1683}{0.0019}} & \textbf{\ms{46.7664}{0.4416}} & \textbf{\ms{12.6988}{0.1597}} & \textbf{\ms{0.1662}{0.0013}} \\ 
\midrule
\multicolumn{7}{l}{\textit{Q→NO3}} \\
Target-only & \ms{0.7097}{0.0197} & \ms{0.3478}{0.0049} & \ms{0.0672}{0.0012} & \ms{0.4596}{0.0109} & \ms{0.2015}{0.0039} & \ms{0.0421}{0.0010} \\ 
Target + Source, no sharing, no alignment & \ms{0.6889}{0.0202} & \ms{0.3324}{0.0058} & \ms{0.0659}{0.0011} & \ms{0.4624}{0.0073} & \ms{0.2036}{0.0005} & \ms{0.0424}{0.0001} \\ 
\textsc{Capri} (full) & \textbf{\ms{0.6513}{0.0198}} & \textbf{\ms{0.3227}{0.0069}} & \textbf{\ms{0.0632}{0.0017}} & \textbf{\ms{0.4418}{0.0084}} & \textbf{\ms{0.1913}{0.0018}} & \textbf{\ms{0.0407}{0.0006}} \\ 
\midrule
\multicolumn{7}{l}{\textit{Q→TP}} \\
Target-only & \ms{0.0761}{0.0021} & \ms{0.0318}{0.0008} & \ms{0.0854}{0.0018} & \ms{0.0722}{0.0007} & \ms{0.0238}{0.0003} & \ms{0.0707}{0.0008} \\ 
Target + Source, no sharing, no alignment & \ms{0.0766}{0.0047} & \ms{0.0325}{0.0011} & \ms{0.0909}{0.0045} & \ms{0.0731}{0.0003} & \ms{0.0242}{0.0004} & \ms{0.0713}{0.0011} \\ 
\textsc{Capri} (full) & \textbf{\ms{0.0676}{0.0014}} & \textbf{\ms{0.0295}{0.0005}} & \textbf{\ms{0.0851}{0.0014}} & \textbf{\ms{0.0712}{0.0009}} & \textbf{\ms{0.0234}{0.0003}} & \textbf{\ms{0.0696}{0.0006}} \\ 
\bottomrule
\end{tabular}
}
\end{table}

\subsection{Temporal Alignment Design}
\label{sec:freq}
Table~\ref{tab:freq} compares temporal alignment formulations with all other components fixed: alignment in the time domain, on the full magnitude spectrum, and on the lowest $S \in \{2, 4, 8\}$ frequencies of the magnitude spectrum. Every frequency-domain variant except $S=8$ on Q→TP outperforms time-domain alignment, and among the tested cutoffs, $S=4$ ($=\lfloor L/4 \rfloor$, used in \textsc{Capri}) gives the lowest RMSE on all three datasets. We therefore regard $S=\lfloor L/4 \rfloor$ as an empirically supported default rather than a theoretically optimal choice.

\begin{table}[H]
\centering
\caption{Temporal alignment design under block missingness (RMSE, mean $\pm$ std over 5 runs). Bold marks the best result in each column.}
\label{tab:freq}
\small
\begin{tabular}{lccc}
\toprule
\textbf{Temporal alignment} & \textbf{Q→SSC} & \textbf{Q→NO3} & \textbf{Q→TP} \\
\midrule
Time-domain alignment & \ms{43.6010}{1.8107} & \ms{0.7262}{0.0371} & \ms{0.0736}{0.0017} \\ 
All-frequency magnitude & \ms{41.3598}{1.7933} & \ms{0.6931}{0.0129} & \ms{0.0714}{0.0013} \\ 
Low-frequency magnitude, $S=2$ & \ms{42.4268}{0.5379} & \ms{0.6961}{0.0169} & \ms{0.0719}{0.0006} \\ 
Low-frequency magnitude, $S=4$ (\textsc{Capri}) & \textbf{\ms{39.1185}{1.0776}} & \textbf{\ms{0.6513}{0.0198}} & \textbf{\ms{0.0676}{0.0014}} \\ 
Low-frequency magnitude, $S=8$ & \ms{42.0893}{0.7403} & \ms{0.7074}{0.0300} & \ms{0.0760}{0.0020} \\ 
\bottomrule
\end{tabular}
\end{table}

\subsection{Inference Cost}
\label{sec:inference_cost}
Because inference latency matters for a 50-step diffusion model, Table~\ref{tab:efficiency} reports the number of trainable parameters, peak GPU memory, and per-window imputation latency for \textsc{Capri} and the diffusion baselines, using 100 samples as in all evaluations. \textsc{Capri} has the fewest trainable parameters and the lowest latency among these models on all three datasets, while peak GPU memory is comparable at this model scale. Since inference is source-free, only the target-domain denoising network is used at test time; the source branch and alignment objectives add cost only during training. Imputing one window still takes 2.04--2.12 seconds, so the cost of iterative sampling should be taken into account in time-critical applications.

\begin{table}[H]
\centering
\caption{Inference cost of diffusion-based methods: trainable parameters, peak GPU memory (MiB), and imputation latency per window (seconds, 100 samples). Bold marks the lowest value in each column.}
\label{tab:efficiency}
\setlength{\tabcolsep}{3pt}
\resizebox{\textwidth}{!}{
\begin{tabular}{lccccccccc}
\toprule
\multirow{2}{*}{\textbf{Method}} & \multicolumn{3}{c}{\textbf{Q→SSC (20 stations)}} & \multicolumn{3}{c}{\textbf{Q→NO3 (12 stations)}} & \multicolumn{3}{c}{\textbf{Q→TP (12 stations)}} \\
\cmidrule(lr){2-4} \cmidrule(lr){5-7} \cmidrule(lr){8-10}
& \textbf{Params} & \textbf{Memory} & \textbf{Latency} & \textbf{Params} & \textbf{Memory} & \textbf{Latency} & \textbf{Params} & \textbf{Memory} & \textbf{Latency} \\
\midrule
CSDI & 413,825 & \textbf{149.9} & 2.32 & 413,697 & \textbf{141.4} & 2.24 & 413,697 & \textbf{141.4} & 2.23 \\ 
PriSTI & 727,634 & 156.0 & 4.29 & 726,066 & 148.8 & 4.25 & 726,066 & 148.8 & 4.25 \\ 
FGTI & 1,052,629 & 154.8 & 3.37 & 975,181 & 145.1 & 3.31 & 975,181 & 145.1 & 3.38 \\ 
\textsc{Capri} & \textbf{395,137} & 161.0 & \textbf{2.04} & \textbf{395,009} & 151.8 & \textbf{2.12} & \textbf{395,009} & 151.8 & \textbf{2.04} \\ 
\bottomrule
\end{tabular}
}
\end{table}

\section{Limitations}
\label{sec:limitations}
First, all three datasets come from one watershed, so our results establish cross-indicator transfer within one monitoring network rather than transfer across watersheds or sensor networks; evaluation on independent networks is an important direction for future work.
Second, the alignment mechanism helps less when the error is dominated by sparse, high-amplitude events, as in the Q→TP point-wise setting (App.~\ref{sec:tp_analysis}): spatial-correlation and low-frequency temporal alignment are most useful when target behavior is captured by spatial dependencies and shared global trends.


\end{document}